\documentclass[acmsmall,nonacm]{acmart}
\AtBeginDocument{%
  }

\usepackage{booktabs}
\usepackage{tabularx}
\usepackage{array}
\usepackage{graphicx}
\usepackage{subcaption}
\usepackage[export]{adjustbox}

\begin{document}

\title{DAL-PCQA++: A Multi-Task Benchmark for Distortion-Level and Language-Driven Point Cloud Quality Assessment}

\author{Swarna Chakraborty}
\orcid{0009-0003-0612-8355}
\email{wnp23@txstate.edu}
\author{Gabriel De Castro Araújo}
\orcid{0000-0002-1795-6741}
\email{gfs34@txstate.edu}
\affiliation{%
  \institution{Department of Computer Science, Texas State University}
  \city{San Marcos}
  \state{Texas}
  \country{USA}
}
\author{Marcelo M. Carvalho}
\orcid{0000-0001-9897-912X}
\affiliation{%
  \institution{Ingram School of Engineering, Texas State University}
  \city{San Marcos}
  \state{Texas}
  \country{USA}
}
\author{Mylene C.Q. Farias}
\orcid{0000-0002-1957-9943}
\email{mylene@txstate.edu}
\affiliation{%
  \institution{Department of Computer Science, Texas State University}
  \city{San Marcos}
  \state{Texas}
  \country{USA}
}

\renewcommand{\shortauthors}{Chakraborty et al.}

\begin{abstract}
Point Cloud Quality Assessment (PCQA) methods traditionally focus on predicting overall perceptual quality scores, providing limited insight into the types and severity of individual distortions. Moving toward interpretable and explainable PCQA requires evaluating whether models can identify these distortions and describe them accurately. We introduce DAL-PCQA++, an extended distortion-aware, language-annotated benchmark comprising 3,542 point clouds from four established PCQA datasets. It covers eleven annotation categories with severity or texture-identifiability levels, overall quality labels, and structured natural-language descriptions. We construct 46,046 instruction-style question–answer pairs spanning distortion presence detection, severity estimation, dominant distortion identification, overall quality classification, and quality description. Evaluation of six multimodal large language models shows that task-specific fine-tuning improves performance across these tasks, while zero-shot performance remains limited under the evaluated protocol. Models using rendered views generally outperform the evaluated point-based models in severity estimation and overall quality prediction. However, rare geometric distortions remain difficult to detect, and fluent quality descriptions can contain incorrect distortion attributes, highlighting the gap between readable explanations and perceptual accuracy. DAL-PCQA++ advances the development and evaluation of interpretable quality assessment by measuring how accurately models identify and communicate specific perceptual degradations. The dataset is publicly available at \url{https://github.com/swarna96/DAL-PCQA-PP}.
\end{abstract}

\ccsdesc[500]{Information systems~Multimedia databases}
\ccsdesc[500]{Computing methodologies~Computer vision}

\keywords{Point cloud quality assessment, Distortion-Aware learning, Vision Language Models, Benchmark Dataset}

\maketitle

\section{Introduction}

\label{sec:introduction}

Point clouds (PCs) represent 3D objects and scenes as sets of points with spatial coordinates and often color, unlike conventional images. They are widely used in virtual and augmented reality, autonomous driving, robotics, and immersive communication. Acquisition, compression, transmission, and rendering can degrade visual quality through photometric distortions (color shifts and blur) and geometric or structural distortions (uneven point density, missing regions, scattered points, and shape deformation). Reliable Point Cloud Quality Assessment (PCQA) is therefore essential for evaluating 3D content and improving multimedia system quality.

Traditional PCQA methods predict overall perceptual quality, typically expressed as a Mean Opinion Score (MOS) derived from human ratings of point cloud samples. Subjective studies follow established quality assessment guidelines~\cite{ITU-P910, ITU-R500} adapted to point cloud content~\cite{su2019perceptual, perry2020quality}. Full-reference and no-reference methods have shown promise in predicting MOS using geometric, photometric, and learned visual features~\cite{tious2024new, chakraborty2025mt}. However, similar scores can mask different distortions, such as severe color degradation in one point cloud and missing geometric structures in another. Distinguishing these distortions helps diagnose quality problems, interpret model predictions, and improve 3D content processing.

Vision-language models (VLMs) offer a path from numerical quality scores to interpretable descriptions. DepictQA~\cite{you2024depicting} uses multimodal learning to describe image quality, while LMM-PCQA~\cite{zhang2024lmm} and PIT-QMM~\cite{gupta2025pit} combine visual and textual information for point cloud quality assessment (PCQA). PointQ-Bench~\cite{poinqbench} extends PCQA evaluation to defect identification, usability assessment, and quality reporting. Yet it remains unclear how reliably these models identify distortion types, distinguish severity levels, and match human perceptual judgments. Detecting a distortion does not imply judging its severity, and a plausible description can still misstate the distortion type or severity.

Our previous work introduced DAL-PCQA~\cite{chakraborty2026dal}, a language-annotated dataset derived from SJTU-PCQA~\cite{sjtu-pcqa} and WPC~\cite{wpc}. DAL-PCQA encompasses ten photometric and geometric distortion categories and provides severity labels on a five-level scale, discrete quality categories, and natural-language descriptions. Fine-tuning multiple VLMs on these annotations improved agreement between generated and reference descriptions and increased correlations between predicted quality categories and MOS. However, the evaluation focused on description generation and overall quality prediction and did not systematically assess whether the models could answer questions about specific distortion characteristics. Moreover, the availability of only two independent distortion ratings for each of the 1,118 samples limited the analysis of inter-observer agreement and variability in perceived severity.

Observers may agree that a point cloud contains a distortion while assigning it different severity ratings, particularly when the distortion is subtle or spatially localized, or when its severity falls near the boundary between adjacent levels. Although a single consensus label simplifies model training, it can obscure the distribution of observer ratings. Collecting additional independent ratings allows us to quantify inter-observer agreement and assess the reliability of the aggregated severity labels.

In this work, we introduce \textbf{DAL-PCQA++}, an expanded distortion-aware, language-annotated benchmark designed to support fine-grained perceptual understanding of point cloud quality. Building on the original DAL-PCQA, the proposed dataset incorporates four established PCQA benchmarks: SJTU-PCQA~\cite{sjtu-pcqa}, WPC~\cite{wpc}, LS-PCQA~\cite{liu2023point}, and BASICS~\cite{ak2024basics}, resulting in 3,542 annotated point clouds. We extend the distortion taxonomy to eleven categories by incorporating moir\'e artifacts and conduct an expanded human annotation study for the two newly included datasets, with at least four independent distortion assessments per sample. The original annotations for SJTU-PCQA and WPC are retained, while distortion categories not assessed in the earlier study are explicitly distinguished from those rated as absent.

Beyond expanding the dataset, we introduce a PCQA benchmark with approximately 46,000 instruction-style question–answer pairs spanning five tasks: distortion presence detection, distortion severity estimation, overall quality classification, dominant distortion identification, and open-ended quality description. We generate the pairs using controlled templates and structured distortion annotations, and use reference-disjoint training, validation, and test splits to prevent content overlap. The benchmark extends language-driven PCQA beyond overall quality prediction and description by testing how well multimodal models detect, grade, and distinguish distortions.

We evaluate zero-shot and fine-tuned vision-language models on the proposed benchmark across question-answering tasks, distortion categories, and source datasets. The experiments assess how well models recognize and describe perceptual distortions in point clouds, highlighting the benefits of distortion-aware supervision and the limitations of current models in assessing point cloud quality. The main contributions of this work are summarized as follows:
\begin{itemize}
    \item \textbf{An expanded distortion-aware PCQA dataset.}
    We extend DAL-PCQA to 3,542 point clouds from four established PCQA benchmarks, covering eleven distortion categories with structured severity labels, overall quality annotations, and natural-language descriptions.

    \item \textbf{An expanded human annotation study.}
    We collect at least four independent distortion assessments per sample for the two newly added datasets and analyze inter-annotator agreement to assess the reliability of the aggregated severity labels.

    \item \textbf{A multi-task benchmark for fine-grained quality understanding.}
    We introduce approximately 46,000 instruction-style question--answer pairs covering distortion detection, severity estimation, overall quality classification, dominant distortion identification, and open-ended quality descriptions, supporting a broader assessment of point cloud quality understanding.

    \item \textbf{An empirical investigation of multimodal models for distortion-aware PCQA.}
    We investigate the capabilities of vision-language models across multiple quality-understanding tasks under zero-shot and fine-tuned settings, examining their ability to recognize distortions, estimate severity, and generate descriptions aligned with human annotations.
\end{itemize}

\section{Related Work}
\label{sec:related_work}

\subsection{Point Cloud Quality Assessment}
\label{sec:related_pcqa}

Traditional PCQA methods estimate perceptual quality from geometry and color. Early Full-Reference (FR) methods compare distorted point clouds with pristine references using geometric distances, structural similarity, and color features \cite{alexiou2020towards,diniz2020multi,diniz2021color,meynet2020pcqm,Yang2020}. When pristine references are unavailable, No-Reference (NR) methods estimate quality from distorted point clouds alone \cite{chetouani2021deep,fan2022no}. Recent NR-PCQA methods use deep learning to extract quality-related features from 3D geometry and color. PCQA-Graphpoint \cite{Tilba23} and Chen \textit{et al.}'s graph convolutional method \cite{chen2024no} model spatial relationships among points to capture structural degradation. Zhu \textit{et al.}'s 3DTA \cite{zhu20243dta} combines two-stage point sampling with a twin-attention transformer to learn 
features directly from point clouds. These results show that learned geometric and structural features can predict perceptual quality.

Multi-view approaches assess point cloud quality from rendered 2D projections. PQA-Net \cite{liu2021pqa} and GMS-3DQA \cite{zhang2024gms} extract visual features to assess perceptual degradation. Hamidi \textit{et al.} \cite{hamidi2025mvaw} proposed MVAW-PCQA, which extracts features independently from six views and adaptively weights them for quality prediction. Shan \textit{et al.} \cite{shan2024contrastive} use contrastive pre-training to learn quality-aware representations from distorted projections and semantic guidance to fuse features across views. R3-PCQA \cite{seo2026r3} uses ray-based reprojection and reinforcement learning to incorporate perceptual priors for viewpoint-dependent observation, selective attention, and multi-view integration. These studies highlight the importance of view selection and aggregation in assessing 3D distortions.

Recent studies highlight the complementary roles of geometric, photometric, and perceptual cues in quality assessment. MM-PCQA \cite{ijcaimm-pcqa} and MT-DPCQA \cite{chakraborty2025mt} combine 3D point clouds with 2D projections to predict quality. DSP-PCQA \cite{li2026dsp} models perceptual preferences through technical and semantic features and their interactions, while MDM-PCQA \cite{qiu2026mdm} models multiple distortion features to improve quality representation and fusion. Structure-aware fusion \cite{xiong2026point} compensates for geometric distortions poorly represented in projections, and QD-PCQA \cite{zhang2026qd} uses quality-aware domain adaptation to improve generalization across distributions. Related work extends these ideas to other modalities: Mithila \textit{et al.} \cite{mithila2026convolutions} use dynamic attention inspired by the human visual system to capture perceptually salient spatial and temporal video features, while Prado \textit{et al.} \cite{prado2025vigblif} use graph-based learning to capture spatial-angular relationships and structure in light field images.

Public datasets with subjective quality scores have enabled systematic comparisons of PCQA methods and improved quality prediction. SJTU-PCQA \cite{sjtu-pcqa} and WPC \cite{wpc} include geometric and color distortions, while the larger LS-PCQA \cite{liu2023point} and BASICS \cite{ak2024basics} offer more diverse content and distortions. Most datasets, however, provide overall perceptual scores without detailed human annotations of which distortions are present and how severe they are. Models trained on these datasets therefore tend to predict overall quality rather than identify specific degradations.

\subsection{Language-Driven Quality Assessment and Perceptual Reasoning Benchmarks}
\label{sec:related_language}

Multimodal large language models (MLLMs) enable detailed visual quality assessment in natural language. DepictQA \cite{you2024depicting} describes image distortions and compares perceptual quality beyond numerical scores. Q-Bench \cite{qbench} evaluates low-level visual perception, quality descriptions, and overall quality judgments, while Q-Instruct \cite{wu2024qinstruct} uses instruction-based supervision to improve MLLMs’ understanding of visual quality. These approaches focus primarily on 2D images, whose distortions differ from those of 3D point clouds.

Language-driven approaches to PCQA combine linguistic and perceptual information. LMM-PCQA \cite{zhang2024lmm} converts quality labels into textual supervision and combines language-based quality features with structural information. CLIP-PCQA \cite{liu2025clip} aligns visual features with textual quality descriptions and uses opinion score distributions to capture variability in subjective judgments. PIT-QMM \cite{gupta2025pit} integrates point clouds, images, and text for NR-PCQA. Other works explore multimodal language models for reference-based quality assessment \cite{watanabe2025full} and language-guided feature learning \cite{xie24}. Li \textit{et al.} \cite{li2026points} connect 2D visual features with 3D geometry using spatial awareness and point–pixel correspondences. Ye \textit{et al.} \cite{ye2026pcqa} use reinforcement learning with quality-related reasoning and ranking-based optimization to improve cross-dataset generalization. These methods focus on overall quality estimation rather than using targeted question answering to assess whether models can identify individual distortion types and judge their severity.

Recent benchmarks test whether multimodal models can identify and explain perceptual degradations rather than simply predict quality scores. PointQ-Bench \cite{poinqbench} uses question-answering tasks for anomaly detection, defect diagnosis, usability assessment, and open-ended quality reporting. It also examines model behavior on ambiguous samples and evaluates generated descriptions. Our prior work, DAL-PCQA \cite{chakraborty2026dal}, paired per-distortion severity annotations with natural-language descriptions for point clouds, demonstrating the benefits of distortion-aware supervision for language-based quality assessment. Assessing individual distortion severity remains important when distortions coexist or observers disagree. Extending these annotations to more diverse point clouds and pairing them with targeted questions and ratings from multiple observers would help investigate these challenges.

\section{Dataset Construction and Human Annotation Study}
\label{sec:dataset}
\subsection{Source Datasets and Data Composition}
\label{sec:dataset_sources}

DAL-PCQA++ is constructed from four established PCQA benchmarks: SJTU-PCQA~\cite{sjtu-pcqa}, WPC~\cite{wpc}, LS-PCQA~\cite{liu2023point}, and BASICS~\cite{ak2024basics}. The original DAL-PCQA dataset contained 1,118 annotated point clouds from SJTU-PCQA and WPC. In this work, we extend the dataset by incorporating 930 samples from LS-PCQA and 1,494 samples from BASICS, resulting in a total of 3,542 annotated point clouds. Table~\ref{tab:dataset_statistics} summarizes the composition of DAL-PCQA++, including the number of reference models, distorted samples, content types, and quality label distributions across the four source datasets.

These datasets cover complementary point cloud content and distortions. SJTU-PCQA focuses on human bodies with geometric and color degradations due to noise, downsampling, and compression. WPC covers various objects distorted by geometric noise, downsampling, and compression. LS-PCQA covers human figures, objects, and animals, while BASICS covers a wider range of content with compression-related degradations. Together, they support studies of how geometric and photometric distortions are perceived across 3D content types.
It is worth noting that the four source datasets were originally developed for subjective quality assessment and provide MOS values that reflect overall perceived quality. We retain these scores and supplement them with structured annotations that describe the presence and severity of individual distortions. Importantly, distortion annotations are collected separately from the original MOS studies and therefore provide an additional level of perceptual information beyond overall quality judgments.

\begin{table*}[t]
\centering
\caption{Statistical summary of the proposed DAL-PCQA++ dataset.}
\label{tab:dataset_statistics}
\small
\setlength{\tabcolsep}{5pt}
\renewcommand{\arraystretch}{1.15}
\begin{tabularx}{\textwidth}{@{}lcc>{\raggedright\arraybackslash}Xc@{}}
\toprule
\textbf{Source} &
\textbf{\#References} &
\textbf{\#Distorted Samples} &
\textbf{Content Type} &
\shortstack{\textbf{Label Distribution}\\
\textbf{(Excellent/Good/Fair/Poor/Bad)}} \\
\midrule
SJTU-PCQA & 9 & 378 & Human bodies & 27/124/88/62/77 \\
WPC & 20 & 740 & Objects & 57/148/198/226/111 \\
LS-PCQA & 85 & 930 & Human bodies, objects, animals & 86/277/414/136/17 \\
BASICS & 75 & 1,494 & Human bodies, objects, animals, scenes & 392/574/274/146/108 \\
\midrule
\textbf{Overall} & \textbf{189} & \textbf{3,542}
& Human bodies, objects, animals, scenes
& \textbf{562/1,123/974/570/313} \\
\bottomrule
\end{tabularx}
\end{table*}

\subsection{Distortion Taxonomy and Annotation Procedure}
\label{sec:distortion_annotation}

\begin{figure*}
    \centering
    \includegraphics[width=\linewidth]{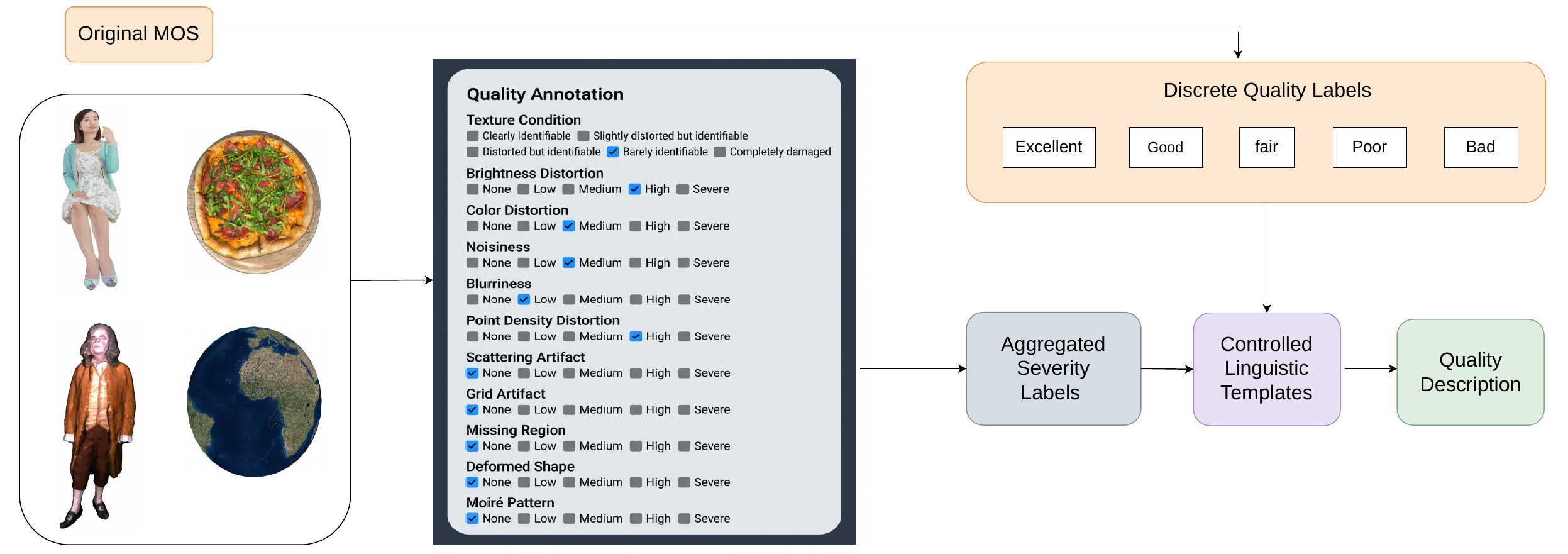}
    
    \caption{Overview of the DAL-PCQA++ dataset annotation and description generation pipeline. Point cloud samples are annotated with distortion-specific severity ratings across eleven categories. Individual ratings are aggregated into final severity labels, while the original MOS values are mapped to discrete quality categories. These annotations are combined using controlled linguistic templates to generate structured natural-language quality descriptions.}

    \label{fig:procedure}
\end{figure*}

Figure~\ref{fig:procedure} shows the DAL-PCQA++ pipeline for annotation and description generation. Adding moir\'e patterns to the DAL-PCQA taxonomy~\cite{chakraborty2026dal} yields eleven categories: texture condition, brightness distortion, color distortion, noise, blur, point density distortion, scattering artifacts, grid artifacts, missing regions, deformed shapes, and moir\'e patterns. These cover photometric degradations in appearance and geometric distortions in point cloud structure.
Distortions are rated on a five-level ordinal scale: None (0), Low (1), Medium (2), High (3), and Severe (4). Texture uses a separate five-level identifiability scale, from clearly identifiable to completely damaged. The new moiré category is assessed only for LS-PCQA and BASICS; for SJTU-PCQA and WPC, it is marked as not assessed, not zero.

We followed the structured assessment procedure from our prior work~\cite{chakraborty2026dal}. In the original DAL-PCQA study, two of three annotators independently rated each sample. For LS-PCQA and BASICS, we expanded the panel to eight annotators, with at least four independent ratings per sample. Annotators viewed both the reference and distorted point clouds interactively using Open3D and assessed each distortion category separately to identify multiple degradations within a single point cloud. They received training before and throughout the annotation process through multiple meetings.

For each dataset, we constructed a calibration block spanning different content and distortion types, containing 100 samples for LS-PCQA and 150 samples for BASICS. All eight annotators completed these blocks first, and their responses informed additional training to clarify the annotation criteria. Inter-annotator reliability was calculated separately for each dataset using these calibration-block ratings. The main annotation samples were organized into six blocks for LS-PCQA and seven blocks for BASICS. Following calibration and additional training, each annotator completed several assigned blocks, with equal numbers of samples assigned to each annotator.

For each point cloud $s$ and distortion category $c$, the final severity label is obtained by averaging the valid ratings and rounding to the nearest discrete level:
\begin{equation}
\hat{y}_{sc} =
\operatorname{round}
\left(
\frac{1}{m_{sc}}
\sum_{r=1}^{m_{sc}} y_{scr}
\right),
\label{eq:severity_aggregation}
\end{equation}
where $y_{scr}$ is the severity assigned by annotator $r$ and $m_{sc}$ is the number of valid ratings.
Each sample retains its original MOS alongside its distortion severity labels. To account for differences in the original MOS scales, dataset-specific transformations and rounding were
applied to assign each sample to one of five overall quality categories: Bad, Poor, Fair, Good, or Excellent. Following DAL-PCQA, controlled language templates combine aggregated distortion labels with overall quality categories to produce structured natural-language descriptions.

\begin{figure*}[t]
\centering
\newcommand{\chickenH}{3.6cm}%
\newcommand{\robotH}{4.2cm}%
\begin{subfigure}[t]{0.4\textwidth}
    \centering
    \includegraphics[height=\chickenH,keepaspectratio]{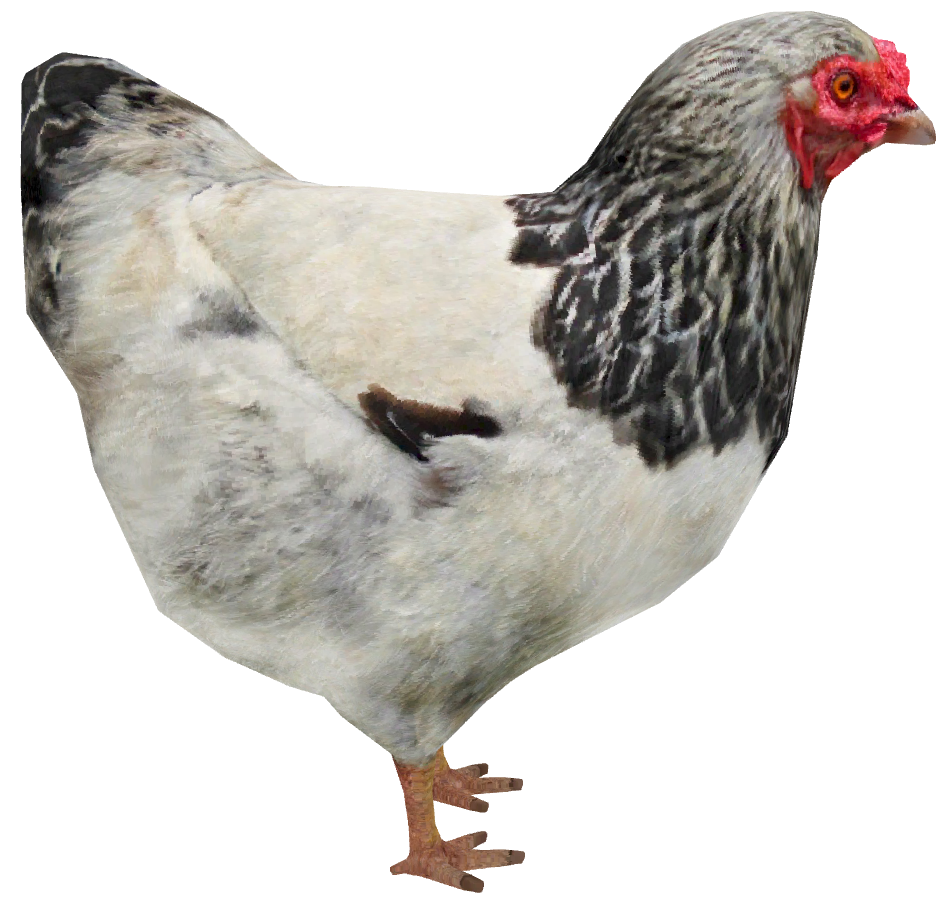}
    \caption{Reference point cloud}
    \label{fig:chicken_ref}
\end{subfigure}
\hfill
\begin{subfigure}[t]{0.4\textwidth}
    \centering
    \includegraphics[height=\chickenH,keepaspectratio]{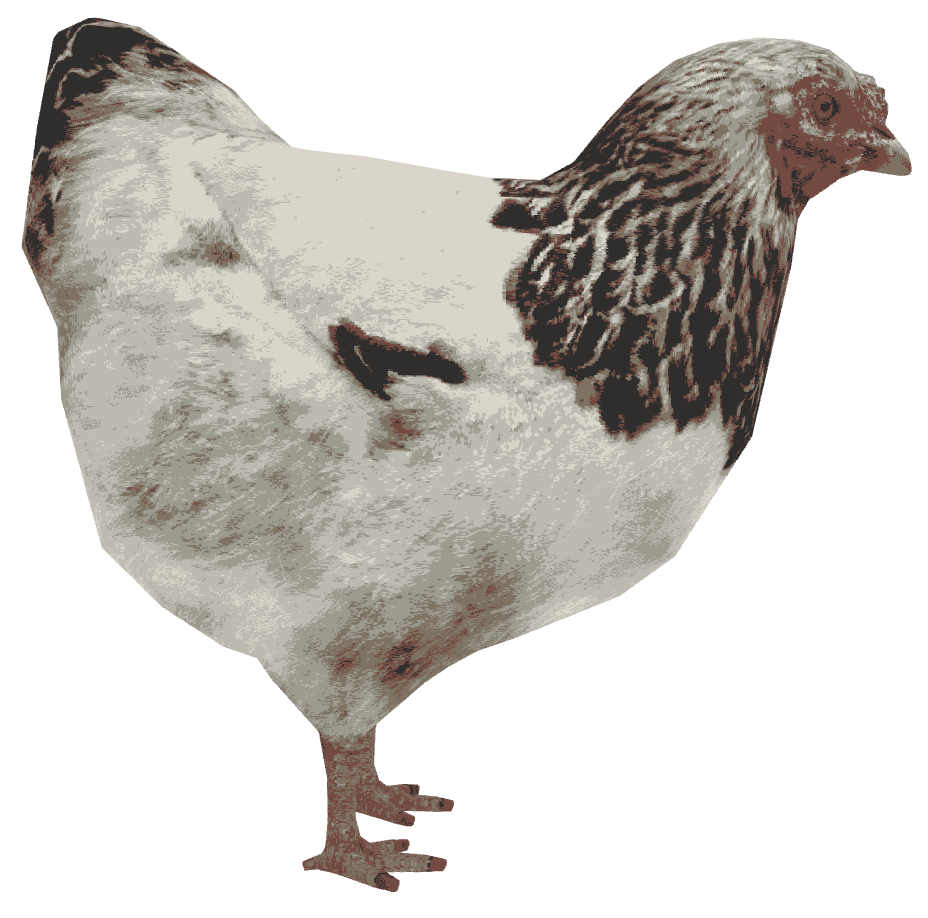}
    \caption{Distorted point cloud}
    \label{fig:chicken_dist}
\end{subfigure}

\vspace{0.4em}

\newsavebox{\bbrefbox}\newsavebox{\bbdistbox}%
\sbox{\bbrefbox}{\includegraphics{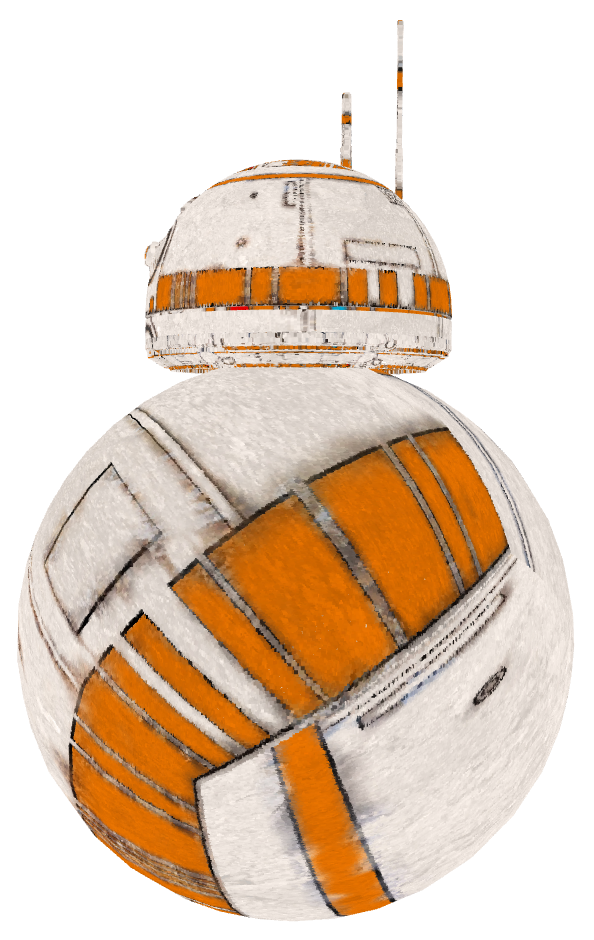}}%
\sbox{\bbdistbox}{\includegraphics{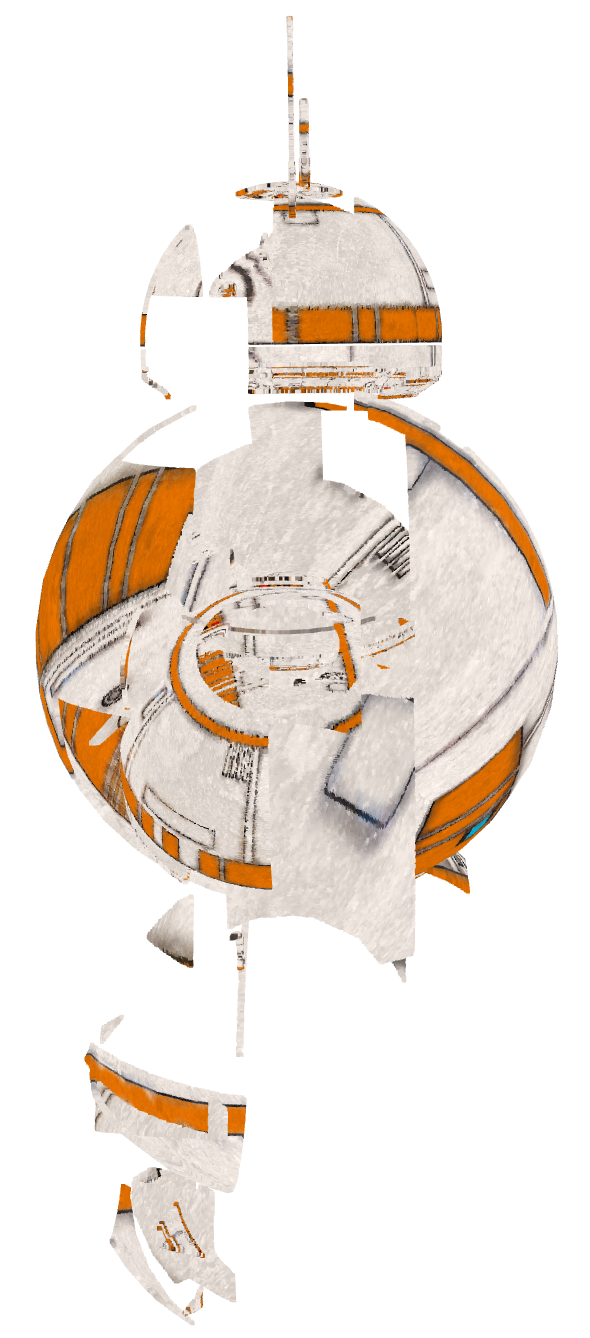}}%
\begin{subfigure}[t]{0.40\textwidth}
    \centering
    \parbox[t][\robotH][t]{\linewidth}{\centering
      \includegraphics[height=\dimexpr\robotH*\ht\bbrefbox/\ht\bbdistbox\relax,valign=t]{figures/bb8_ref.png}}
    \caption{Reference point cloud}
    \label{fig:robot_ref}
\end{subfigure}
\hfill
\begin{subfigure}[t]{0.59\textwidth}
    \centering
    \parbox[t][\robotH][t]{\linewidth}{\centering
      \includegraphics[height=\robotH,valign=t]{figures/bb8_distorted.png}}
    \caption{Distorted point cloud}
    \label{fig:robot_dist}
\end{subfigure}
\caption{Representative examples of reference and distorted point clouds from the dataset.
The top row shows a sample, where the distorted version exhibits visible color and texture degradation.
The bottom row shows a sample, where the distorted version contains severe geometric degradation and missing regions.}
\label{fig:distortion_examples}
\end{figure*}
Figure~\ref{fig:distortion_examples} compares reference and distorted point clouds for two representative LS-PCQA samples. The chicken (Fig.~\ref{fig:chicken_dist}) shows noticeable color degradation but retains its overall geometry, while the robot (Fig.~\ref{fig:robot_dist}) suffers substantial geometric degradation: missing regions, deformation, and scattering artifacts. Table~\ref{tab:fig2_annotations} lists the corresponding distortion annotations and overall quality scores.

\begin{table}[t]
\caption{Distortion annotations, MOS, and generated quality descriptions for the distorted samples in Fig.~\ref{fig:distortion_examples}.}
\label{tab:fig2_annotations}
\small
\begin{tabularx}{0.8\textwidth}{@{}l>{\raggedright\arraybackslash}X>{\raggedright\arraybackslash}X@{}}
\toprule
 & \textbf{Chicken (Fig.~\ref{fig:chicken_dist})} & \textbf{Robot (Fig.~\ref{fig:robot_dist})} \\
\midrule
Texture condition   & Distorted but identifiable & Slightly distorted but identifiable \\
Color distortion    & High   & None   \\
Scattering artifact & None   & Medium \\
Missing region      & None   & Severe \\
Deformed shape      & None   & Severe \\
Other distortions   & None   & None   \\
\midrule
MOS                 & 3.04   & 1.80   \\
Rounded MOS         & 3.00   & 2.00   \\
Overall quality     & Fair   & Poor   \\
\midrule
Quality description &
``In this point cloud, the texture is distorted but identifiable. On the photometric side, we observe no perceptible brightness distortion, a high level of color distortion, no perceptible noise, and no perceptible blurriness; on the geometric side, we observe no perceptible point density distortion, no perceptible scattering artifact, no perceptible grid artifact, no perceptible missing region, no perceptible deformed shape, and no perceptible moire pattern. The overall quality is rated as fair.'' &
``From a perceptual viewpoint, the texture is slightly distorted but identifiable. Geometric distortions are characterized by no perceptible point density distortion, a medium level of scattering artifact, no perceptible grid artifact, a severe level of missing region, a severe level of deformed shape, and no perceptible moire pattern, and photometric distortions by no perceptible brightness distortion, no perceptible color distortion, no perceptible noise, and no perceptible blurriness. The overall quality is rated as poor.'' \\
\bottomrule
\end{tabularx}
\end{table}

\subsection{Inter-Annotator Agreement and Reliability}
\label{sec:annotation_reliability}

Inter-annotator reliability matters for distortion-level PCQA because observers may perceive distortion severity differently, especially when distortions are subtle or adjacent severity levels are hard to distinguish. To assess annotator agreement and the reliability of aggregated severity labels in LS-PCQA and BASICS, we use three complementary measures: Krippendorff's $\alpha$, quadratic-weighted Cohen's $\kappa$, and the intraclass correlation coefficient (ICC). We calculated these inter-annotator reliability separately for each dataset using its calibration block, which was completed by all eight annotators.

\textbf{Krippendorff's $\alpha$:} This chance-adjusted measure compares observed disagreement in severity ratings for the same distortion with disagreement expected from random pairs drawn from the overall rating distribution~\cite{krippendorff1989content, hayes2007answering}. It treats Low versus Medium as a smaller disagreement than None versus Severe. Unlike pairwise measures, it supports multiple annotators and varying numbers of ratings per sample, making it suitable for our study.

We use the interval-distance formulation, which penalizes disagreements according to the squared difference between severity levels. It is defined as
\begin{equation}
\alpha = 1-\frac{D_o}{D_e},
\label{eq:krippendorff_alpha}
\end{equation}
where $D_o$ represents the observed disagreement and $D_e$ denotes the disagreement expected by chance. Let $u$ represent an annotated sample-category pair, $m_u$ the number of valid ratings for item $u$, and $n=\sum_u m_u$ the
total number of ratings across eligible items. The observed disagreement is
\begin{equation}
D_o = \frac{1}{n} \sum_u \frac{1}{{m_u-1}} \  \ 
\sum_{i\neq j}
(v_{iu}-v_{ju})^2,
\label{eq:observed_disagreement}
\end{equation}
where $v_{iu}$ denotes the rating assigned by annotator $i$ to item $u$. Items with fewer than two valid ratings are excluded. The expected disagreement is
\begin{equation}
D_e =
\frac{1}{n(n-1)} \ \ 
\sum_{c=0}^{4}
\sum_{k=0}^{4}
n_c n_k(c-k)^2,
\label{eq:expected_disagreement}
\end{equation}
where $n_c$ and $n_k$ denote the frequencies of the corresponding severity ratings. An $\alpha$ value of 1 indicates perfect agreement, whereas a value of 0 indicates agreement at the level expected by chance. Negative values indicate greater disagreement than expected by chance.

\textbf{Quadratic-weighted Cohen's $\kappa$:}
While Krippendorff's $\alpha$ considers agreement across the annotation panel, quadratic-weighted Cohen's $\kappa$ measures how consistently two annotators rate the same items \cite{cohen1968weighted}. It accounts for chance agreement while assigning smaller penalties to disagreements between neighboring severity levels and larger penalties to more distant ratings. For instance, two annotators assigning Medium and High severity demonstrate closer agreement
than annotators assigning None and Severe.

For two annotators, quadratic-weighted $\kappa$ is defined as

\begin{equation}
\kappa_w =
1 -
\frac{
\sum_{i=1}^{K}\sum_{j=1}^{K}
w_{ij}o_{ij}
}{
\sum_{i=1}^{K}\sum_{j=1}^{K}
w_{ij}e_{ij}
},
\label{eq:weighted_kappa}
\end{equation}
where $K=5$ is the number of severity levels, $o_{ij}$ is the observed proportion of ratings assigned to categories $i$ and $j$, and $e_{ij}$ is the corresponding expected proportion under independence. The quadratic disagreement weight is
\begin{equation}
w_{ij} = \frac{(i-j)^2}{(K-1)^2}.
\label{eq:kappa_weights}
\end{equation}

Since Cohen's $\kappa$ is calculated between two annotators, we obtain a panel-level measure by averaging the weighted $\kappa$ values across annotator pairs, following Light's generalization~\cite{light1971measures}:
\begin{equation}
\bar{\kappa}_w =
\frac{2}{R(R-1)}
\sum_{a<b}\kappa_w^{(a,b)},
\label{eq:mean_weighted_kappa}
\end{equation}
where $R$ is the total number of annotators and $\kappa_w^{(a,b)}$ represents the agreement between annotators $a$ and $b$ on their commonly rated items. This measure allows us to examine how consistently individual annotators assess
distortion severity relative to one another.

\textbf{Intraclass Correlation Coefficient:}
In addition to agreement between individual annotators, we examine the reliability of the aggregated severity ratings using the Intraclass Correlation Coefficient (ICC) \cite{shrout1979intraclass,mcgraw1996forming}.
Specifically, ICC(2,$k$) evaluates how reliably the average rating from $k$ annotators distinguishes between items. Unlike the previous measures, which focus on differences among individual ratings, ICC(2,$k$) considers the reliability of their average. A high ICC indicates that differences between items are consistently reflected in the averaged ratings, suggesting that a comparable group of annotators would be expected to produce similar average severity scores. This measure is particularly important for DAL-PCQA++ because the final distortion severity labels used for model training and evaluation are derived by averaging the individual human ratings.

We use the two-way random-effects, absolute-agreement, average-measures ICC, treating both items and annotators as random effects. For a balanced matrix of $N$ items rated by $k$ annotators,
\begin{equation}
\mathrm{ICC}(2,k) =
\frac{MS_R-MS_E}{MS_R+\dfrac{MS_C-MS_E}{N}},
\label{eq:icc}
\end{equation}
where $MS_R$, $MS_C$, and $MS_E$ are the between-item, between-annotator, and residual mean squares from a two-way ANOVA, respectively. Absolute agreement accounts for systematic differences between annotators.

The three metrics capture complementary aspects of annotation reliability: Krippendorff's $\alpha$ measures overall agreement beyond chance, quadratic-weighted $\kappa$ measures pairwise consistency, and ICC(2,$k$) measures the reliability of averaged severity ratings. Table~\ref{tab:inter_annotator_agreement} shows higher agreement for LS-PCQA than for BASICS ($\alpha$: 0.718 vs.\ 0.652; $\kappa$: 0.720 vs.\ 0.644). ICC(2,$k$) is higher than both agreement measures in each dataset, indicating excellent reliability for LS-PCQA (0.928) and good reliability for BASICS (0.796). This supports DAL-PCQA++'s use of averaged human ratings as stable estimates of perceived distortion severity despite differences in individual judgments.

\begin{table}[t]
\centering
\caption{Inter-annotator reliability of distortion
severity annotations for LS-PCQA and BASICS.}
\label{tab:inter_annotator_agreement}
\small
\setlength{\tabcolsep}{6pt}
\begin{tabular}{lccc}
\toprule
\textbf{Dataset} &
\textbf{Krippendorff's $\alpha$} &
\textbf{Quadratic-weighted Cohen’s$\bar{\kappa}_w$} &
\textbf{ICC(2,$k$)} \\
\midrule
LS-PCQA & 0.718 & 0.720 & 0.928 \\
BASICS  & 0.652 & 0.644 & 0.796 \\
\bottomrule
\end{tabular}
\end{table}

\section{DAL-PCQA++ Question-Answering Benchmark}
\label{sec:benchmark}

The annotations described in Section \ref{sec:dataset} record the distortions that affect each point cloud, how severe they are, and how good the point cloud overall looks. To evaluate whether VLMs can recover this information, we converted the annotations into a question-answering benchmark. Each question is generated directly from the structured labels, so every answer can be traced to the  human annotations. This section describes the benchmark tasks, how questions and answers are generated, how the data are split, and how the model responses are scored. The models evaluated on the benchmark are presented in Section~5.

\subsection{Task Design}
\label{sec:tasks}

\begin{figure*}[t]
  \centering
  \includegraphics[width=\textwidth]{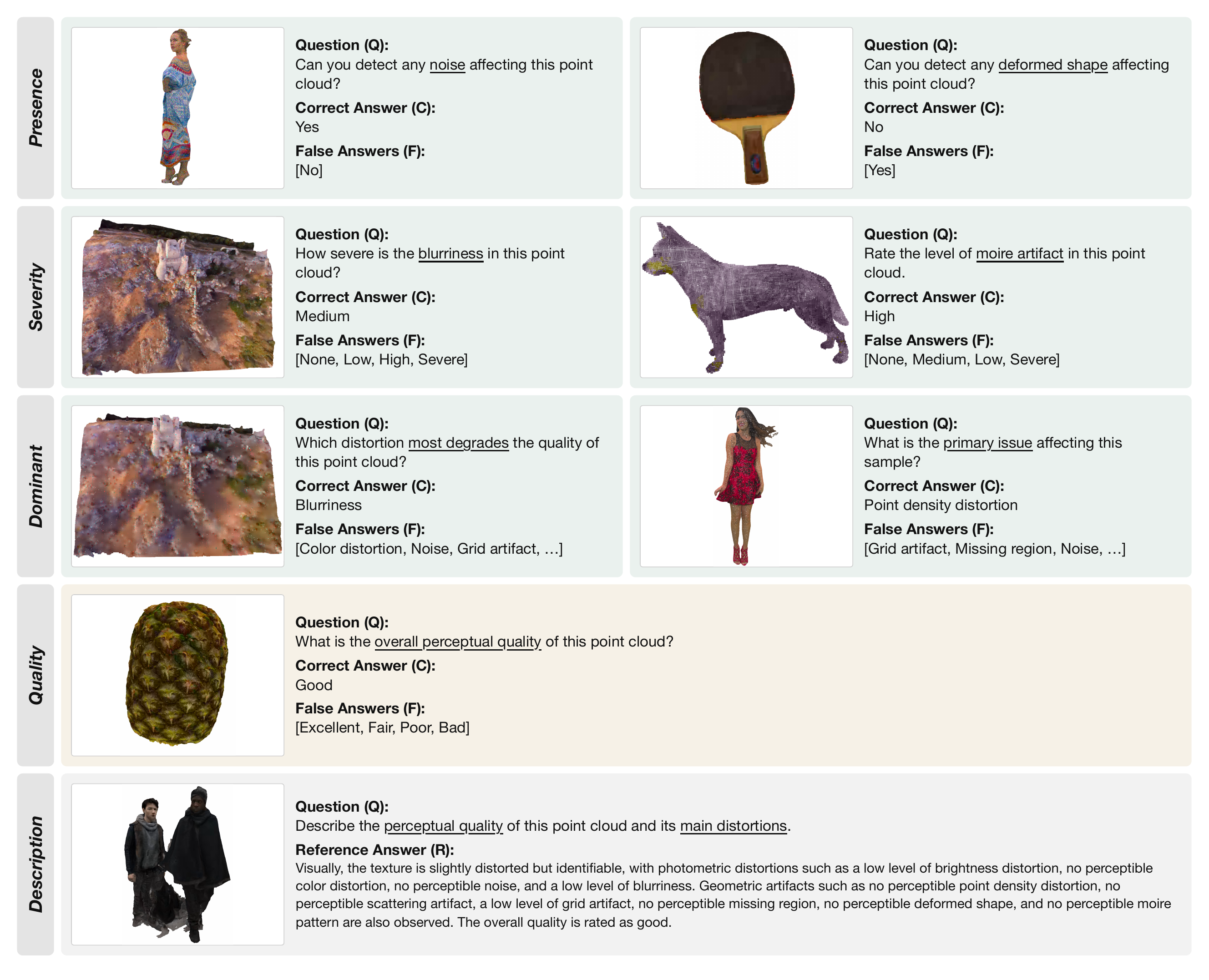}
  \caption{Example questions from the DAL-PCQA++ benchmark. Each row shows one task with examples drawn from different source datasets. For multiple-choice tasks, the correct answer (C) is listed together with the remaining options (F); the open-ended description task is shown with its reference answer (R).}
  \label{fig:benchmark_card}
\end{figure*}

The benchmark contains five tasks, each probing a different aspect of point cloud quality understanding. Table~\ref{tab:tasks} summarizes their question formats, answer spaces, number of question--answer pairs, and evaluation metrics, while Fig.~\ref{fig:benchmark_card} illustrates representative questions and their corresponding answers for each task. 

\begin{enumerate}
    \item \textbf{Distortion presence detection} asks whether a given distortion is visible in a point cloud (e.g., ``Can you detect any noise affecting this point cloud?''). It tests whether a model can recognize individual degradations, independent of their strength.
    \item \textbf{Distortion severity estimation} asks how strong a given distortion is, on the five-level scale used during annotation (None, Low, Medium, High, Severe). Texture condition is assessed on its own five-level identifiability scale, from \emph{clearly identifiable} to \emph{completely damaged}, and is reported separately from the other categories. This task goes beyond detection: a model can recognize that a distortion is present and still misjudge its strength.
    \item \textbf{Dominant distortion identification} asks which distortion degrades the point cloud the most. Answering it requires comparing the severity of several distortions within the same sample.
    \item \textbf{Overall quality prediction} asks for the overall perceptual quality on the five-level scale (Excellent, Good, Fair, Poor, Bad).
    \item \textbf{Quality description} asks the model to describe the perceptual quality of the point cloud and its main distortions in free text. The reference answer is the structured description generated from the aggregated labels.
\end{enumerate}
The first four tasks are posed as multiple-choice questions, which constrain the answer space and allow unambiguous scoring. The description task is open-ended and evaluates whether a model can summarize the same information in natural language.

\begin{table*}[t]
  \caption{Overview of the benchmark tasks. Pair counts are given for the full benchmark and for the test split.}
  \label{tab:tasks}
  \small
  \begin{tabularx}{\textwidth}{@{}l l X r r X@{}}
    \toprule
    Task & Format & Answer space & \#Pairs & \#Test & Metrics \\
    \midrule
    Presence detection  & 2-option MCQ  & Yes / No                                   & 17,710 & 3,025 & Acc., Precision, Recall, F1 \\
    Severity estimation & 5-option MCQ  & None--Severe, five-level texture identifiability scale                    & 17,710 & 3,025 & Exact acc., $\pm$1 acc., MAE, SRCC \\
    Dominant distortion & 10/11-option MCQ & Assessed categories + ``no significant distortion'' & 3,542 & 605 & Accuracy \\
    Overall quality     & 5-option MCQ  & Excellent--Bad                             & 3,542 & 605 & Acc., macro-F1, PLCC, SRCC \\
    Quality description & Open-ended    & Free text                                  & 3,542 & 605 & Label recoverability, LLM judge \\
    \midrule
    Total & & & 46,046 & 7,865 & \\
    \bottomrule
  \end{tabularx}
\end{table*}

\subsection{Question and Answer Generation}
\label{sec:qa_generation}

All question--answer pairs are generated automatically using the aggregated labels for each point cloud (Eq.~\ref{eq:severity_aggregation}), its overall quality category, and its reference description. The answer to each question is obtained by applying rules to the corresponding labels.

\paragraph{\textbf{Answer rules:}}
A distortion is \emph{present} if its aggregate severity is low or higher. The severity and overall quality questions use their labels directly. The dominant distortion is the assessed category with the highest severity, excluding the texture condition because it measures texture identifiability rather than distortion severity. If all compared categories are rated None, the answer is ``no significant distortion''.

\paragraph{\textbf{Multiple-choice format:}}Each multiple-choice question lists lettered options and instructs, “Answer with the letter only.” Options are shuffled independently per question so position does not reveal the correct answer. The only exception is distortion severity, whose ordered options always run from None (A) to Severe (E). Dominant-distortion options include all categories assessed for the sample, even absent ones, so the list does not reveal which distortions affect the point cloud.

\paragraph{\textbf{Question templates:}}
Questions are generated from task-specific templates, with the distortion name inserted as needed (Fig.~\ref{fig:benchmark_card}). Each task uses several templates for training and holds out one for validation and testing. Unseen wording reduces the chance that fine-tuned models succeed by memorizing phrasing rather than assessing the point cloud.

\paragraph{\textbf{Category sampling:}}
Asking about all eleven categories per sample would make presence and severity questions dominate the benchmark and yield mostly “No” and “None” answers, since most samples contain few distortions. For each point cloud, we instead ask presence and severity questions about four distortion categories and texture. For presence, we sample four assessed categories uniformly to represent both present and absent distortions. For severity, we prioritize categories rated Low or higher, then fill remaining slots with absent categories to give more weight to otherwise rare, informative ratings. Each point cloud contributes 13 question–answer pairs: five for presence, five for severity, and one each for dominant distortion, overall quality, and description.

\paragraph{\textbf{Categories not assessed:}}
As described in Section~\ref{sec:dataset}, Moir\'e artifacts were annotated only in LS-PCQA and BASICS. In SJTU-PCQA and WPC, Moir\'e was not assessed: it was excluded from distortion-specific questions, the response options for identifying the dominant distortion, and all evaluation metrics. Overall, Moir\'e was assessed in 410 of the 605 point clouds in the test split.

\paragraph{\textbf{Data splits:}}
To prevent content leakage, we keep all distorted versions of each reference point cloud in the same split. We split each source dataset’s references approximately 70/15/15, ensuring every source is represented in training, validation, and testing. These splits contain 2,433, 504, and 605 point clouds (31,629, 6,552, and 7,865 question–answer pairs), respectively. The test split includes 240 point clouds from BASICS, 170 from LS-PCQA, 111 from WPC, and 84 from SJTU-PCQA. Training questions use training templates; validation and test questions use the held-out templates described above.

\subsection{Evaluation Protocol}
\label{sec:protocol}

\paragraph{\textbf{Answer parsing:}}
For multiple-choice questions we map each response to an option letter. Models that follow the instruction answer with a bare letter, which we take directly. For models that answer in prose (zero-shot DepictQA, PointLLM and ShapeLLM), we use a model-specific parser. It accepts an explicit option letter, or the option text named in the response when it matches exactly one option. Responses that cannot be mapped to an option are counted as incorrect. The ground truth comes from the annotation labels, through the meaning of the chosen option, not from its letter. Scoring is therefore unaffected by the shuffled option order.

\paragraph{\textbf{Presence detection:}}
We report accuracy together with precision, recall, and F1, treating ``Yes'' as the positive class. Because most distortions are absent in most samples, accuracy alone can be high for a model that rarely answers ``Yes''. Conversely, a model that always answers ``Yes'' obtains perfect recall while its precision equals the proportion of present distortions. F1 exposes both behaviors, and we use it as the primary measure for this task.

\paragraph{\textbf{Severity estimation:}}
Let $y_i$ and $\hat{y}_i$ denote the annotated and predicted severity levels of question $i$, with $N$ questions in total. We report exact accuracy, within-one accuracy, mean absolute error, and the Spearman rank correlation (SRCC) between $\hat{y}$ and $y$:
\begin{equation}
  \mathrm{Acc}_{\pm1} = \frac{1}{N}\sum_{i=1}^{N} \mathbb{1}\left[\,|\hat{y}_i - y_i| \le 1\,\right], \qquad
  \mathrm{MAE} = \frac{1}{N}\sum_{i=1}^{N} |\hat{y}_i - y_i| .
\end{equation}

Exact accuracy measures the proportion of correctly predicted severity levels, while within-one accuracy allows deviations of one level. MAE accounts for how far a prediction is from the annotated level, whereas SRCC evaluates the rank correlation between predicted and annotated severity levels. Metrics are computed for each distortion category and macro-averaged across categories. Texture condition is reported separately because it uses a different scale.

\paragraph{\textbf{Dominant distortion and overall quality}:}
For the dominant distortion task, we report accuracy, counting a prediction as correct if it matches any of the tied highest-severity categories. For overall quality, we report accuracy and macro-F1 over the five categories. We report Pearson (PLCC) and Spearman rank (SRCC) correlations between the predicted quality level and the normalized MOS, which measure whether predictions follow the ordering of subjective scores even when the exact category is missed.

\paragraph{\textbf{Quality description:}}
The reference descriptions follow fixed templates, so measures based on word overlap would mainly reward a model for reproducing the template wording. Instead, we evaluate what a description says using two complementary measures.

The first is \emph{label recoverability}, which checks whether a description reports the same distortion levels as the annotations. Every reference description states a level for each assessed distortion using a fixed set of phrases, such as ``no perceptible noise'' (None) or ``a medium level of grid artifact'' (Medium), and ends with the overall quality category (e.g., ``The overall quality is rated as good''). We search each generated description for the same phrases and record, for every distortion it mentions, the level it states. These recovered levels are then compared with the annotated levels using four measures:
\begin{itemize}
  \item \textbf{Coverage}: the fraction of assessed distortions for which the description states a level. A distortion that the description does not mention is counted as not covered.
  \item \textbf{Presence}: a distortion is considered described as present if the description assigns it a level of Low or higher, and absent otherwise, including when it is not mentioned. We compare this with the annotated presence and report precision, recall, and F1. We also report the hallucination rate, the fraction of distortions described as present that are annotated as absent.
  \item \textbf{Level agreement}: for the distortions the description mentions, the exact accuracy, within-one accuracy, and MAE between the stated and annotated levels.
  \item \textbf{Overall quality}: the quality category stated in the description, compared with the annotated category (accuracy) and correlated with the normalized MOS (PLCC and SRCC).
\end{itemize}

Label recoverability provides a precise measure but is sensitive to the wording of the reference descriptions. Consequently, it does not credit semantically equivalent descriptions of distortions expressed in different terms, a pattern commonly observed in models evaluated without fine-tuning. To address this limitation, a second measure uses an \emph{LLM judge}. The text-only language model Qwen2.5-3B-Instruct receives both the reference and generated descriptions and assigns an agreement score on a scale from 1 to 5. The scoring instructions specify three criteria: agreement on the distortion types identified, agreement on their severity, and consistency between the overall quality assessments.

\section{Benchmarking Multimodal Models}
\label{sec:experiments}

We use DAL-PCQA++ to assess how well current multimodal models characterize point cloud quality at the level of individual distortions. We evaluate models that process rendered 2D views or raw 3D point clouds, both zero-shot and after fine-tuning on the training split. This section describes the models and setup, reports results for five benchmark tasks, and analyzes performance by distortion category, source dataset, and task.

\subsection{Evaluated Models}
\label{sec:models}

We evaluated six models from three groups. 
\begin{enumerate}
    \item \textbf{General-purpose vision-language models.} LLaVA-1.5-7B~\cite{liu2024improved}, InternVL3-8B~\cite{zhu2025internvl3}, and Qwen3-VL-8B~\cite{bai2025qwen3} are instruction-tuned models trained on large collections of natural images. They represent three successive generations of open vision-language models, and they cover different vision encoders and language backbones.

    \item \textbf{Quality-oriented vision-language model.} DepictQA~\cite{you2024depicting} is a vision-language model trained specifically to describe image quality and distortions. It allows us to test whether pretraining on image quality assessment transfers to point clouds.

    \item \textbf{3D point cloud language models.} PointLLM-7B~\cite{xu2024pointllm} and ShapeLLM-7B~\cite{qi2024shapellm} connect a point cloud encoder to a large language model. PointLLM uses a Point-BERT encoder, and ShapeLLM uses the ReCon++ encoder. Both models receive the colored point cloud directly, so they have access to the 3D geometry rather than to rendered views.
\end{enumerate}

The 2D models receive four rendered views of each point cloud, generated with the projection procedure of MM-PCQA~\cite{ijcaimm-pcqa}. The four views are tiled into a single $2\times2$ image, so that each question is answered from one image that shows the point cloud from several viewpoints. The input image resolution is $336\times336$ for LLaVA,
$448\times448$ for InternVL and Qwen, and $224\times224$ for DepictQA. PointLLM receives 8,192 points selected by farthest point sampling, while ShapeLLM receives 10,000 randomly sampled points.

\subsection{Experimental Setup}
\label{sec:setup}

\paragraph{\textbf{Zero-shot evaluation:}}
In the zero-shot setting, each model is used with its released weights. It receives the question exactly as it appears in the benchmark, including the lettered options and the instruction ``Answer with the letter only'' for multiple-choice questions (Section~\ref{sec:qa_generation}). The answers are generated with greedy decoding and scored with the protocol of Section~\ref{sec:protocol}. %

\paragraph{\textbf{Fine-tuning:}}
All models are fine-tuned for two epochs using AdamW, a learning rate of $2\times10^{-4}$, and an effective batch size of 16. LoRA~\cite{hu2022lora} adapters with rank 16 and a scaling factor of 32 are applied to the language model, except for DepictQA, which retains its pretrained adapter's scaling factor of 16. The vision or point cloud encoder remains frozen. Each question--answer pair is treated as an independent single-turn example: the model receives the point cloud and a single question, and the loss is computed only over the answer tokens, including the end-of-sequence token. This formulation prevents the model from conditioning on answers to earlier questions about the same point cloud and matches the query format used at test time.

\paragraph{\textbf{Reference baselines:}} Table~\ref{tab:main_results} reports two baselines to show what performance is possible without point-cloud input. The constant-answer baseline always predicts “Yes” for presence questions and uses the most frequent training label for each severity category, texture condition, and overall quality. For dominant distortion, it predicts blurriness, the most frequent among accepted highest-severity training answers.

\subsection{Overall Results}
\label{sec:overall}

\begin{figure}
    \centering
    \includegraphics[width=0.9\textwidth]{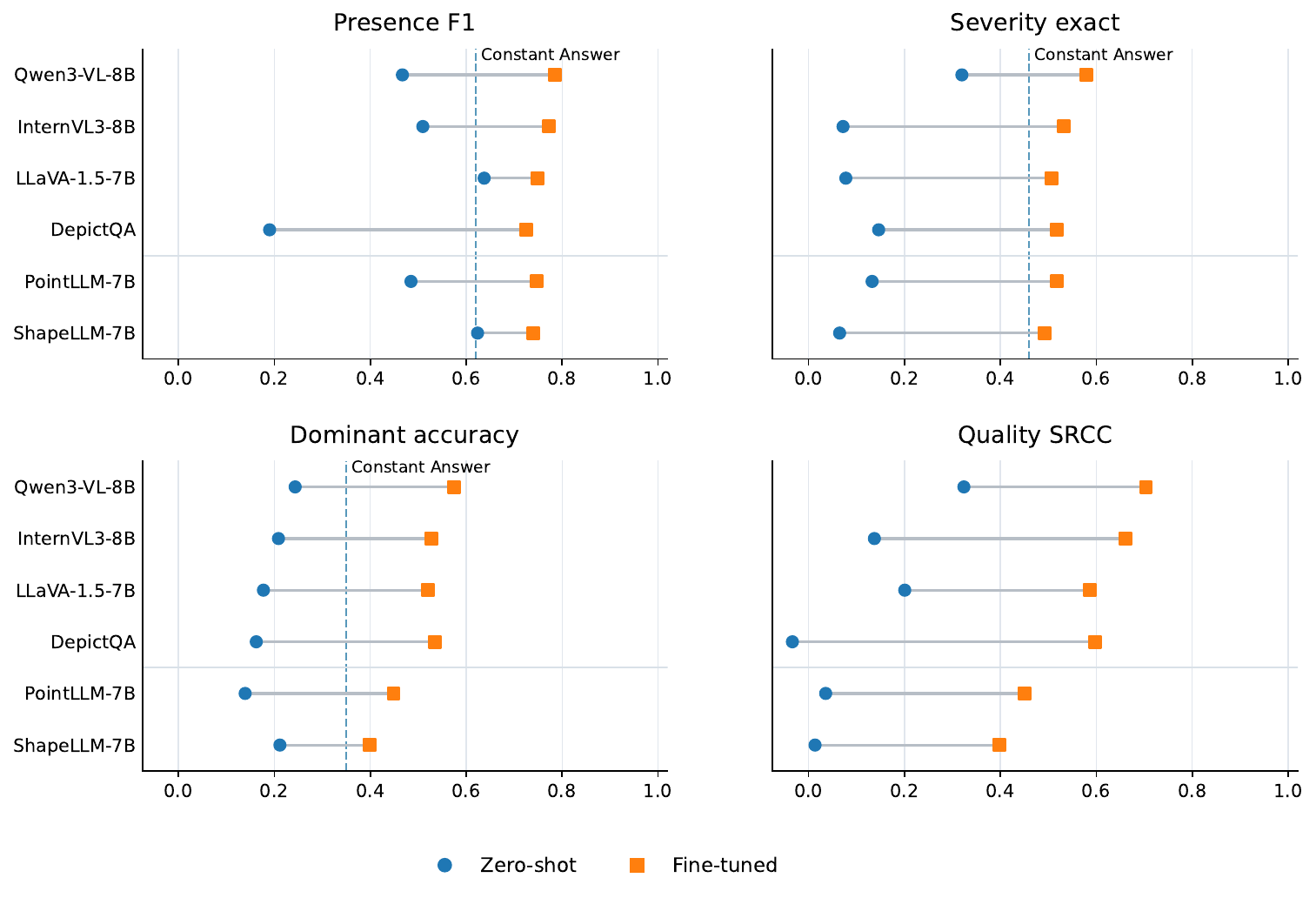}
    \caption{Comparison of zero-shot and fine-tuned
    performance across six multimodal models on four
    DAL-PCQA++ benchmark metrics. Circles denote
    zero-shot results and squares denote fine-tuned
    results. a longer rightward shift indicates a larger improvement within that metric.Dashed lines indicate Constant answer
    baselines where applicable.}
    \label{fig:finetuning_gains}
\end{figure}

\begin{table*}[t]
  \caption{Results on the DAL-PCQA++ test split. Severity metrics are macro-averaged over the distortion categories; texture is reported separately. Quality correlations are computed between the predicted quality level and the normalized MOS. The judge score is the mean LLM-judge rating (1--5) of the quality descriptions. Best value per setting in \textbf{bold}.}
  \label{tab:main_results}
  \small
  \setlength{\tabcolsep}{2.0pt}
  \begin{tabular}{@{}l cc ccc c c ccc c@{}}
    \toprule
    & \multicolumn{2}{c}{Presence} & \multicolumn{3}{c}{Severity} & Texture & Dominant & \multicolumn{3}{c}{Overall quality} & Descr. \\
    \cmidrule(lr){2-3}\cmidrule(lr){4-6}\cmidrule(lr){7-7}\cmidrule(lr){8-8}\cmidrule(lr){9-11}\cmidrule(lr){12-12}
    Model & F1 & Rec. & Exact & $\pm$1 & SRCC & Exact & Acc. & Acc. & PLCC & SRCC & Judge \\
    \midrule
    \multicolumn{12}{@{}l}{\emph{Reference baselines}} \\
    Random choice & 0.48 & 0.50 & 0.20 & 0.53 & -- & 0.20 & 0.17 & 0.20 & -- & -- & -- \\
    Constant answer & 0.64 & 1.00 & 0.46 & 0.85 & -- & 0.40 & 0.35 & 0.32 & -- & -- & -- \\
    \midrule
    \multicolumn{12}{@{}l}{\emph{Zero-shot}} \\
    LLaVA-1.5-7B & \textbf{0.64} & 1.00 & 0.08 & 0.29 & 0.14 & 0.19 & 0.18 & 0.21 & 0.19 & 0.20 & 1.63 \\
    InternVL3-8B & 0.51 & 0.53 & 0.07 & 0.17 & 0.13 & 0.28 & 0.21 & 0.30 & 0.14 & 0.14 & \textbf{2.41} \\
    Qwen3-VL-8B & 0.47 & 0.37 & \textbf{0.32} & \textbf{0.68} & \textbf{0.34} & \textbf{0.30} & \textbf{0.24} & \textbf{0.33} & \textbf{0.35} & \textbf{0.32} & 1.10 \\
    DepictQA & 0.19 & 0.13 & 0.15 & 0.39 & 0.15 & 0.24 & 0.16 & 0.25 & 0.00 & -0.03 & 1.73 \\
    PointLLM-7B & 0.48 & 0.51 & 0.13 & 0.50 & -0.03 & 0.23 & 0.14 & 0.21 & 0.04 & 0.04 & 1.33 \\
    ShapeLLM-7B & 0.62 & 1.00 & 0.06 & 0.21 & 0.00 & 0.19 & 0.21 & 0.23 & 0.01 & 0.01 & 1.25 \\
    \midrule
    \multicolumn{12}{@{}l}{\emph{Fine-tuned (LoRA)}} \\
    LLaVA-1.5-7B & 0.75 & 0.74 & 0.51 & 0.90 & 0.42 & 0.43 & 0.52 & 0.41 & 0.60 & 0.59 & 2.99 \\
    InternVL3-8B & 0.77 & 0.77 & 0.53 & 0.92 & 0.48 & 0.41 & 0.53 & 0.44 & 0.67 & 0.66 & 3.11 \\
    Qwen3-VL-8B & \textbf{0.78} & 0.79 & \textbf{0.58} & \textbf{0.94} & \textbf{0.56} & \textbf{0.45} & \textbf{0.57} & \textbf{0.44} & \textbf{0.72} & \textbf{0.70} & \textbf{3.24} \\
    DepictQA & 0.73 & 0.72 & 0.52 & 0.89 & 0.42 & 0.35 & 0.53 & 0.36 & 0.60 & 0.60 & 3.07 \\
    PointLLM-7B & 0.75 & 0.75 & 0.52 & 0.90 & 0.41 & 0.36 & 0.45 & 0.36 & 0.46 & 0.45 & 3.06 \\
    ShapeLLM-7B & 0.74 & 0.70 & 0.49 & 0.87 & 0.24 & 0.37 & 0.40 & 0.37 & 0.43 & 0.40 & 3.14 \\
    \bottomrule
  \end{tabular}
\end{table*}
Table \ref{tab:main_results} summarizes model performance across all tasks, and Figure \ref{fig:finetuning_gains} compares zero-shot and fine-tuned performance.

\paragraph{Zero-shot performance is generally limited.}
Without task-specific fine-tuning, most zero-shot models perform below the constant-answer baseline on severity estimation, dominant distortion identification, and overall quality classification. For distortion severity estimation, five of the six models achieve exact-match accuracies below chance, ranging from 0.06 to 0.15. Qwen3-VL, the best-performing zero-shot model on this task, attains an accuracy of 0.32, below the constant-answer baseline of 0.46. The correlation between predicted and annotated severity does not exceed 0.34. Overall quality accuracy ranges from 0.21 to 0.33. Qwen3-VL slightly exceeds the constant-answer baseline of 0.32, while the remaining models fall below it. Quality correlations remain limited, reaching at most 0.35 PLCC and 0.32 SRCC. Accuracies for dominant distortion classification (0.14--0.24) are close to chance and substantially below the accuracy obtained by consistently predicting \emph{blurriness} (0.35).

Under zero-shot evaluation, distortion presence detection reveals two contrasting error patterns. LLaVA and ShapeLLM respond ``Yes'' to nearly all presence queries, achieving recall of 1.00 but F1 scores no higher than that of the constant-answer baseline. In contrast, Qwen3-VL and DepictQA infrequently predict the presence of a distortion, yielding recall values of 0.37 and 0.13, respectively. PointLLM sometimes produces responses outside the permitted options. Taken together, these results indicate that the evaluated models' general visual capabilities do not transfer reliably to point-cloud distortion classification, severity estimation, or overall quality assessment in the absence of task-specific supervision.

\paragraph{Fine-tuning improves every model on every task.}
Figure \ref{fig:finetuning_gains} shows a rightward shift from zero-shot to fine-tune for every model across all four plotted metrics. In severity estimation and dominant-distortion identification, all models move from below the constant-answer baseline to above it. Fine-tuned presence F1 scores cluster closely together, whereas overall quality SRCC shows a wider separation between models. Thus, fine-tuning improves all evaluated models, but differences in their ability to assess overall quality remain. Qwen3-VL achieves the strongest overall performance: a presence F1 of 0.78, severity accuracy of 0.58 and SRCC of 0.56, dominant-distortion accuracy of 0.57, and overall quality PLCC of 0.72 and SRCC of 0.70. Its overall quality accuracy of 0.44 matches InternVL at the reported precision. InternVL ranks second in severity accuracy and in severity and overall quality correlations. InternVL and DepictQA share the second-highest dominant-distortion accuracy at 0.53. The newer general-purpose models show the strongest correlations with the annotations and mean opinion scores (MOS), suggesting that stronger vision–language backbones may also improve distortion-level assessment. Despite its image-quality-oriented pretraining, DepictQA does not always outperform the general-purpose models, suggesting that the benefits of this pretraining may not transfer readily to rendered point clouds in this evaluation.

\paragraph{2D models generally outperform 3D models on severity and quality.}
Figure \ref{fig:finetuning_gains} and Table \ref{tab:main_results} show that the fine-tuned models achieve comparable F1 scores for presence detection but differ more substantially in SRCC for overall quality. PointLLM and ShapeLLM achieve presence F1 scores of 0.75 and 0.74, respectively. However, their SRCCs for severity (0.41 and 0.24, respectively) and overall quality (0.45 and 0.40, respectively) are lower than those of all four rendered-view models, whose SRCCs range from 0.42 to 0.56 for severity and from 0.59 to 0.70 for overall quality. The two 3D models also yield the lowest accuracies among the fine-tuned models for dominant-distortion classification. %

Two factors may explain the observed results. First, both encoders subsample each point cloud to a fixed number of points, which may remove local information about variations in point density, spatial dispersion, and fine-scale noise. Second, the encoders were pretrained to recognize object categories and shapes, tasks for which sensitivity to low-level degradations may confer little benefit or even impair recognition. These findings suggest that representations learned for object recognition may not preserve the local cues relevant to perceptual quality assessment. The development of quality-aware 3D encoders therefore remains an open research problem.

\subsection{Results by Distortion Category}
\label{sec:per_category}

\begin{table}[t]
  \caption{Per-category results of the fine-tuned models: prevalence of the category (fraction of its presence questions whose ground-truth answer is “Yes”), presence F1, and severity SRCC. Values are averaged over the 6 fine-tuned models, with the range across models in parentheses.}
  \label{tab:per_category}
  \small
  \setlength{\tabcolsep}{2.8pt}
  \begin{tabular}{@{}lcll@{}}
    \toprule
    Category & Prevalence & Presence F1 & Severity SRCC \\
    \midrule
    Brightness & 0.42 & 0.50 (0.41--0.68) & 0.29 (0.24--0.35) \\
    Color & 0.48 & 0.74 (0.69--0.78) & 0.31 (0.27--0.37) \\
    Noise & 0.62 & 0.71 (0.56--0.78) & 0.49 (0.14--0.65) \\
    Blurriness & 0.55 & 0.74 (0.67--0.81) & 0.46 (0.21--0.62) \\
    Moir\'e$^\dagger$ & 0.28 & 0.55 (0.37--0.65) & 0.52 (0.42--0.66) \\
    \midrule
    Point density & 0.59 & 0.69 (0.61--0.74) & 0.30 (0.00--0.55) \\
    Scattering & 0.24 & 0.43 (0.33--0.54) & 0.49 (0.39--0.58) \\
    Grid & 0.09 & 0.28 (0.00--0.50) & 0.35 (0.08--0.53) \\
    Missing region & 0.20 & 0.31 (0.00--0.56) & 0.46 (0.21--0.71) \\
    Deformed shape & 0.12 & 0.30 (0.00--0.55) & 0.53 (0.22--0.74) \\
    \midrule
    Texture$^\ddagger$ & 0.88 & 0.93 (0.92--0.94) & 0.45 (0.26--0.57) \\
    \bottomrule
  \end{tabular}
  \par\smallskip\footnotesize $^\dagger$LS-PCQA and BASICS only. $^\ddagger$Presence of any texture degradation; SRCC on the texture identifiability scale.
\end{table}

\begin{figure*}[t]
    \centering

    \begin{subfigure}[t]{0.495\textwidth}
        \centering
        \includegraphics[width=\linewidth,  height=0.5\textwidth]
        {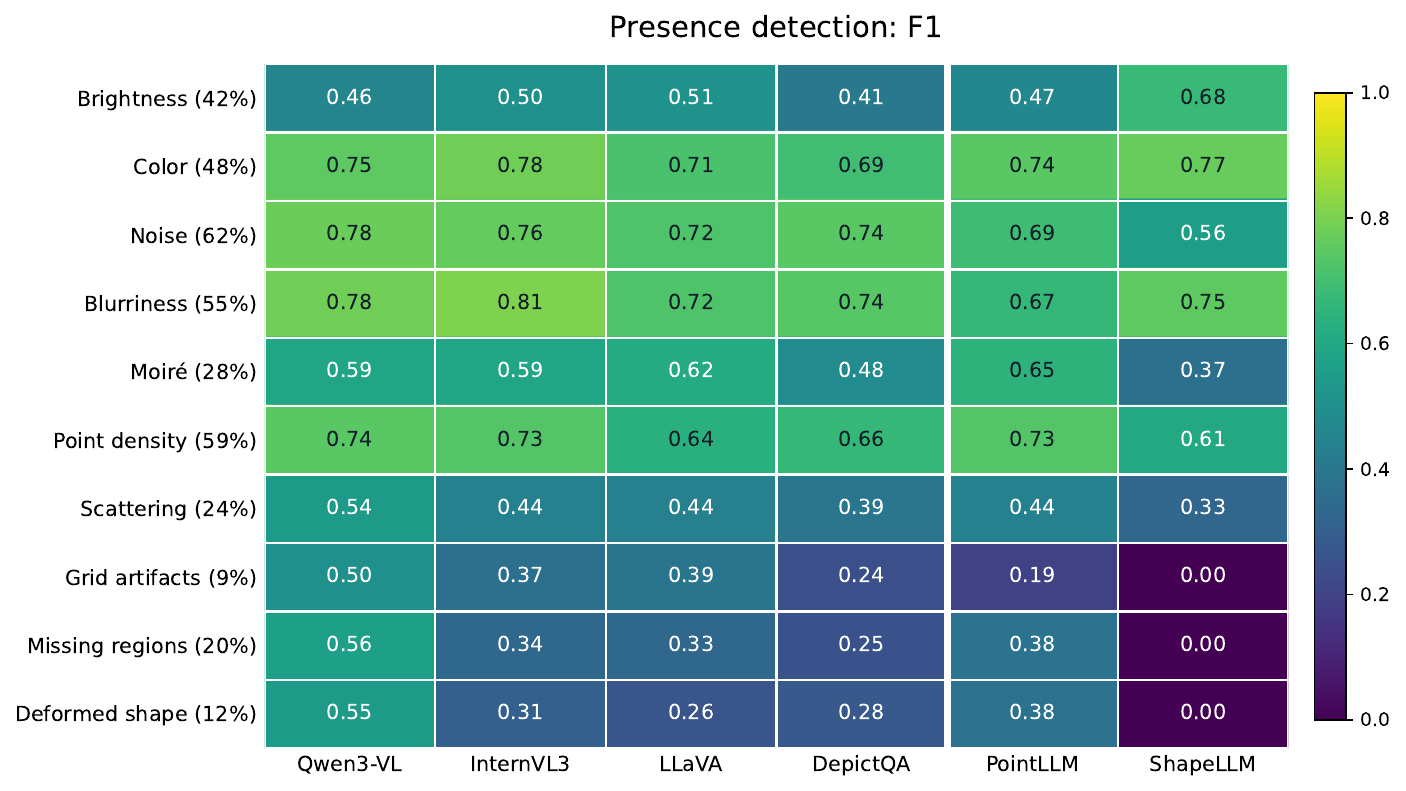}
        \caption{Distortion presence detection (F1).}
        \label{fig:distortion_presence_f1}
    \end{subfigure}%
    \hspace{0.005\textwidth}%
    \begin{subfigure}[t]{0.495\textwidth}
        \centering
        \includegraphics[width=\linewidth,  height=0.5\textwidth]
        {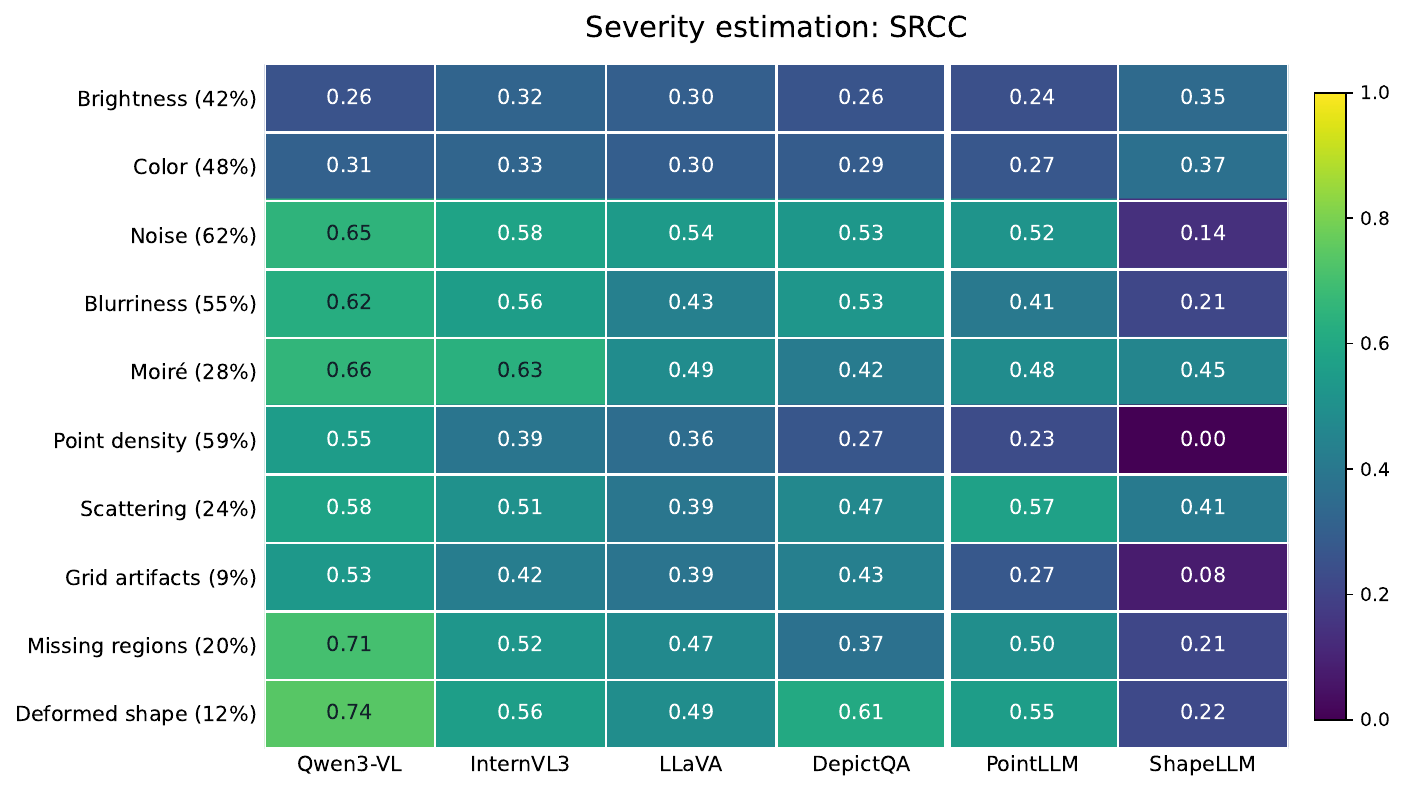}
        \caption{Distortion severity estimation (SRCC).}
        \label{fig:distortion_severity_srcc}
    \end{subfigure}

    \caption{Distortion-specific performance of six
    fine-tuned multimodal models on DAL-PCQA++.
    (a) Presence detection F1 and (b) severity
    estimation SRCC across ten distortion categories.
    Percentages beside category names indicate
    the prevalence of positive instances among
    presence questions. Moir\'e is evaluated only
    on LS-PCQA and BASICS. Texture condition is
    excluded because it uses a separate severity
    scale.}

    \label{fig:distortion_heatmaps}
\end{figure*}

Table \ref{tab:per_category} reports the F1 score for distortion presence and the SRCC for distortion severity by category, with both metrics averaged across the six fine-tuned models. Figure \ref{fig:distortion_heatmaps} presents the corresponding results for each model. For each distortion category, prevalence is defined as the proportion of presence questions for which the reference answer is “Yes.”

\paragraph{Rare geometric distortions are rarely detected.}
Grid artifacts, missing regions, and deformed shapes have the lowest prevalence (9--20\%), and they obtain the lowest presence F1 (0.28--0.31 on average). Detection performance also varies across models (Fig. \ref{fig:distortion_presence_f1}). For grid artifacts, Qwen3-VL achieves the highest F1 (0.50), followed by LLaVA (0.39) and InternVL (0.37), while ShapeLLM obtains zero. ShapeLLM also obtains zero F1 for missing regions and deformed shapes. These categories achieve average severity SRCCs of 0.35–0.53 despite their low presence F1.

\paragraph{Prevalence does not explain all of the difficulty.}
The brightness distortion has a prevalence of 42\%, but it has one of the lowest severity SRCCs (0.29) and a presence F1 of only 0.50. Brightness changes are hard to judge without a reference, because a darker or lighter rendering can also result from the content, the lighting, or the rendering settings. Point density distortion has a high prevalence (59\%), but its severity SRCC varies strongly between models (0.00–0.55) and is lowest for the 3D models (figure \ref{fig:distortion_severity_srcc}). The deformed shape and moiré achieve the highest average severity correlations (0.53 and 0.52), followed by noise and scattering (both 0.49).

Figure~\ref{fig:distortion_heatmaps} provides a more detailed comparison of performance across individual models and distortion categories. The results underscore the difficulty of detecting rare geometric distortions and indicate that the evaluated 3D language models generally perform worse at estimating distortion severity than models that use rendered views.

\subsection{Results by Source Dataset}
\label{sec:per_source}

\begin{table}[t]
  \caption{Results of the fine-tuned models by source dataset, averaged over the 6 fine-tuned models.}
  \label{tab:per_source}
  \small
  \setlength{\tabcolsep}{3.5pt}
  \begin{tabular}{@{}lcccccc@{}}
    \toprule
    & Presence & \multicolumn{2}{c}{Severity} & Dominant & Quality & Descr. \\
    \cmidrule(lr){2-2}\cmidrule(lr){3-4}\cmidrule(lr){5-5}\cmidrule(lr){6-6}\cmidrule(lr){7-7}
    Source & F1 & Exact & SRCC & Acc. & SRCC & Judge \\
    \midrule
    SJTU-PCQA & 0.67 & 0.30 & 0.34 & 0.50 & 0.53 & 2.46 \\
    WPC & 0.87 & 0.48 & 0.31 & 0.60 & 0.57 & 2.80 \\
    LS-PCQA & 0.68 & 0.45 & 0.47 & 0.46 & 0.54 & 2.94 \\
    BASICS & 0.74 & 0.61 & 0.54 & 0.48 & 0.46 & 3.58 \\
    \bottomrule
  \end{tabular}
\end{table}

\begin{figure}[tb]
    \centering
    \includegraphics[width=0.6\linewidth]{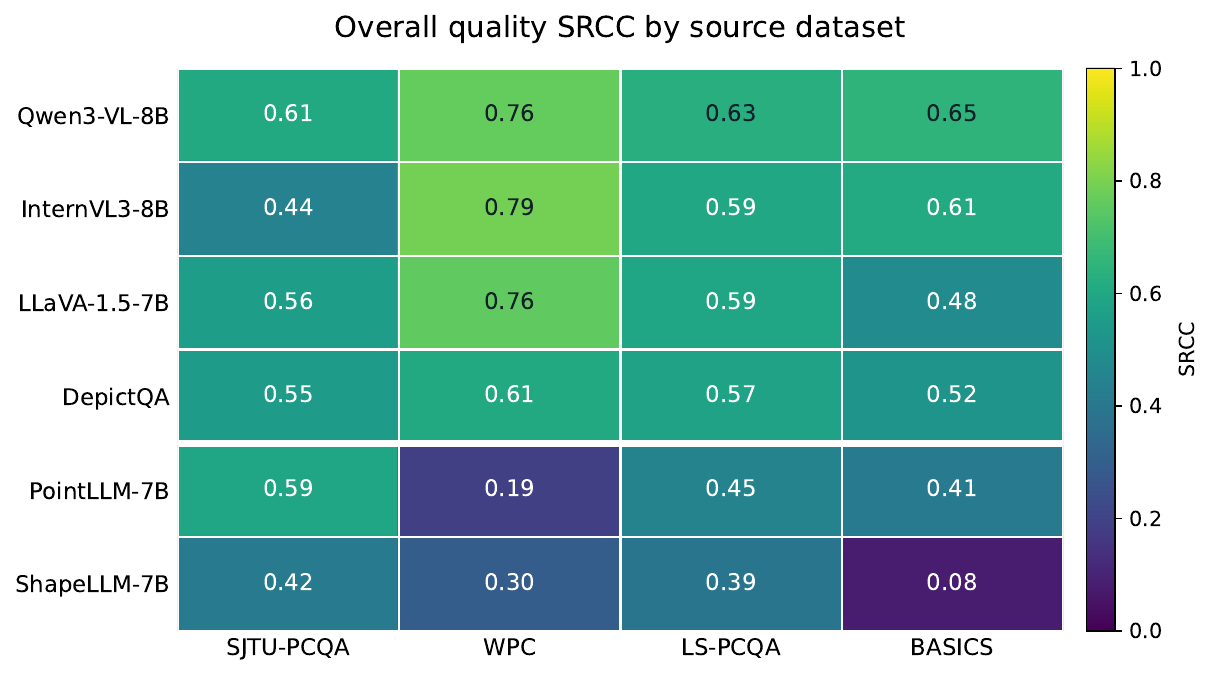}
    \caption{Overall quality prediction performance of
six fine-tuned multimodal models across the four
source datasets. Each cell reports the Spearman
Rank Correlation Coefficient (SRCC) between
predicted quality levels and normalized MOS.
The heatmap highlights model-specific differences
across datasets.}
    \label{fig:source_quality_heatmap}
\end{figure}
Table \ref{tab:per_source} reports the performance by source dataset, averaged across the six fine-tuned models. Performance varies between datasets and sources. SJTU-PCQA has the lowest average presence F1 (0.67), severity accuracy (0.30), and description judge score (2.46). BASICS achieves the highest severity accuracy (0.61), severity SRCC (0.54), and judge score (3.58), but the lowest overall quality SRCC (0.46). WPC achieves the highest presence F1 (0.87) but the lowest severity SRCC (0.31). The average overall quality of SRCC varies less between sources, ranging from 0.46 to 0.57. Multiple factors may contribute to these differences. BASICS contributes the largest share of the training data, which may favor its distortion types. Also, because the splits are disjoint at the reference level, the SJTU-PCQA and WPC test sets contain only two and three reference point clouds, respectively (84 and 111 samples). Their results therefore depend strongly on these few contents.

Although the average overall quality correlations are relatively similar across datasets, Figure~\ref{fig:source_quality_heatmap} reveals considerable differences among individual models. Qwen3-VL achieves the highest SRCC on SJTU-PCQA (0.61), LS-PCQA (0.63), and BASICS (0.65), while InternVL performs best on WPC (0.79). The differences are particularly noticeable for the 3D-based models. For example, on WPC, PointLLM achieves an SRCC of 0.19 compared with 0.79 for InternVL. Similarly, ShapeLLM obtains an SRCC of only 0.08 on BASICS, despite the dataset-level average of 0.46. However, PointLLM remains competitive on SJTU-PCQA, achieving the second-highest SRCC (0.59). 
\subsection{Quality Descriptions}
\label{sec:descriptions}

\begin{table*}[t]
  \caption{Quality description results of the fine-tuned models. Label recoverability: fraction of assessed distortions given a level (coverage), presence F1 and hallucination rate of the distortions stated as present, exact accuracy and MAE of the stated levels, and correlation of the stated overall quality with MOS. The judge score is the mean LLM-judge rating (1--5). Best value in bold.}
  \label{tab:description}
  \small
  \begin{tabular}{@{}lcccccccc@{}}
    \toprule
    & & \multicolumn{2}{c}{Presence} & \multicolumn{2}{c}{Level} & \multicolumn{2}{c}{Overall quality} & \\
    \cmidrule(lr){3-4}\cmidrule(lr){5-6}\cmidrule(lr){7-8}
    Model & Coverage & F1 & Halluc.$\downarrow$ & Exact & MAE$\downarrow$ & PLCC & SRCC & Judge \\
    \midrule
    LLaVA-1.5-7B~\cite{liu2024improved} & 0.97 & 0.62 & 0.41 & 0.59 & 0.59 & 0.59 & 0.58 & 2.99 \\
    InternVL3-8B~\cite{zhu2025internvl3} & 0.99 & 0.63 & 0.36 & 0.63 & 0.51 & 0.69 & 0.68 & 3.11 \\
    Qwen3-VL-8B~\cite{bai2025qwen3} & 0.99 & \textbf{0.68} & 0.36 & 0.64 & \textbf{0.46} & \textbf{0.73} & \textbf{0.71} & \textbf{3.24} \\
    DepictQA~\cite{you2024depicting} & 0.99 & 0.59 & 0.37 & 0.62 & 0.56 & 0.59 & 0.60 & 3.07 \\
    PointLLM-7B~\cite{xu2024pointllm} & 0.99 & 0.61 & 0.39 & 0.61 & 0.53 & 0.53 & 0.51 & 3.06 \\
    ShapeLLM-7B~\cite{qi2024shapellm} & \textbf{1.00} & 0.59 & \textbf{0.33} & \textbf{0.64} & 0.49 & 0.32 & 0.29 & 3.14 \\
    \bottomrule
  \end{tabular}
\end{table*}

Table \ref{tab:description} reports label-recoverability metrics and judge scores for fine-tuned descriptions.

\paragraph{\textbf{Fine-tuned descriptions cover the annotation categories but contain errors:}}
After fine-tuning, all models state a level for 97–100\% of the assessed distortion categories. However, high coverage does not guarantee accuracy: presence F1 ranges from 0.59 to 0.68, and 33–41\% (hallucination rate) of the distortions described as present are annotated as absent.
\paragraph{\textbf{Quality predictions from descriptions remain correlated with MOS:}}
We compare the overall quality category extracted from each description (Table \ref{tab:description}) with the model’s multiple-choice quality prediction (Table \ref{tab:main_results}). The two forms of prediction generally show similar correlations with MOS. For example, Qwen3-VL achieves a PLCC of 0.73 through descriptions and 0.72 through multiple-choice answers. This indicates comparable alignment with subjective quality scores, although it does not establish that the two outputs assign the same quality category to individual samples.

\paragraph{\textbf{Judge scores do not always align with recoverability metrics:}}
Fine-tuned judge scores range from 2.99 to 3.24, while label recoverability and overall quality correlations reveal additional differences between models. For example, ShapeLLM receives the second-highest judge score, although its description-based quality predictions have the lowest SRCC with MOS (0.29). The shared template structure may contribute to these similar scores. Label recoverability provides a more direct assessment of whether descriptions report the annotated distortion types and levels correctly.

\paragraph{\textbf{Zero-shot descriptions rarely use the annotation vocabulary:}}
Zero-shot models generally describe quality in their own words, limiting the applicability of exact-phrase label recovery. We therefore report their LLM-judge scores, which do not require exact phrase matching. As shown in Table \ref{tab:main_results}, these scores range from 1.10 to 2.41, below those of the fine-tuned models. InternVL receives the highest zero-shot judge score (2.41), while Qwen3-VL receives the lowest (1.10). Because the judge may be sensitive to wording and structure, this difference should not be attributed solely to greater perceptual accuracy after fine-tuning.
\section{Discussion and Limitations}
\label{sec:discussion}

\paragraph{\textbf{Main findings:}}
The experiments yielded four main findings. First, general-purpose visual pretraining alone is insufficient for point cloud quality assessment. In other words, without task-specific training, most zero-shot models performed below the constant-answer baseline. Second, fine-tuning on DAL-PCQA++ improved performance for every model in all evaluated tasks, with the best-performing general-purpose vision–language model achieving an overall quality PLCC of 0.72 and SRCC of 0.70 with MOS. These results indicate that distortion-level annotations provide task-specific supervision not supplied by general-purpose pretraining. Third, rare geometric distortions remained difficult to detect, while brightness and point-density distortions had low average severity correlations. Fourth, models that processed 3D point clouds directly matched the distortion detection performance of 2D models but were less effective at grading distortion severity. This gap may reflect the fact that current 3D encoders are designed primarily for object recognition rather than perceptual quality assessment.

\paragraph{\textbf{Recommendations for evaluation:}}
Because most distortions are absent or weak in most point clouds, accuracy-based metrics can be high without looking at the input. So, Presence F1 should be complemented by precision and recall, while  exact accuracy should be accompanied by severity correlation and MAE to capture errors in the predicted levels. Moreover, LLM-judge scores may be sensitive to wording while structure and exact-phrase matching may miss valid paraphrases. So description evaluation should combine label recoverability with semantic assessment.

\paragraph{\textbf{Limitations:}}
The benchmark has some limitations. First, templated questions and reference descriptions make every answer traceable to a human annotation but limit language variety and coverage to the eleven annotated categories. Second, results depend on the tested setup: 2D models use four fixed rendered views, 3D models use subsampled point clouds, and all models have 7–8 billion parameters and share one LoRA fine-tuning configuration to keep comparisons controlled and reproducible within our compute budget. Larger or proprietary models and other fine-tuning strategies may yield different results and are easy to evaluate with the model-independent benchmark and protocol.

\paragraph{\textbf{Future directions:}}
These findings suggest developing distortion-sensitive rather than distortion-invariant 3D encoders; asking questions that require locating distortions, comparing versions of the same content, or explaining how distortions affect quality; and extending the annotation protocol to other immersive media, including dynamic point clouds, meshes, neural radiance fields, and Gaussian splatting.

\section{Conclusion}
We presented DAL-PCQA++, a distortion-aware and language-annotated benchmark for point cloud quality assessment. The dataset contains 3,542 point clouds from four established PCQA datasets, annotated with the presence and severity of eleven distortion categories, overall quality categories derived from MOS, and natural-language descriptions. From these annotations, we built a question-answering benchmark of about 46,000 question--answer pairs that covers five tasks: distortion presence detection, severity estimation, dominant distortion identification, overall quality classification, and quality description. Our experiments with six multimodal models show that current models cannot reliably assess point cloud distortions without task-specific training, but that fine-tuning on DAL-PCQA++ improves them substantially. The best model reaches an overall quality SRCC of 0.70 with MOS, while also identifying and grading individual distortions. At the same time, the benchmark exposes some limitations of current large multimodal models: rare geometric distortions are often missed, adjacent severity levels are hard to distinguish, models that take 3D point clouds as input grade distortions worse than models that read rendered views, and descriptions that look correct can still report distortions that are absent. By making these strengths and weaknesses measurable, DAL-PCQA++ moves point cloud quality assessment beyond a single score toward an interpretable understanding of what is wrong with a point cloud and how severe it is.
\bibliographystyle{ACM-Reference-Format}

\bibliography{references}

@String{Computing = "Computing" }

@String{Computer = "{IEEE} Computer" }

@String{Springer = "Springer-Verlag" }

@inproceedings{you2024depicting,
  title={Depicting beyond scores: Advancing image quality assessment through multi-modal language models},
  author={You, Zhiyuan and Li, Zheyuan and Gu, Jinjin and Yin, Zhenfei and Xue, Tianfan and Dong, Chao},
  booktitle={European Conference on Computer Vision},
  pages={259--276},
  year={2024},
  organization={Springer}
}

@inproceedings{zhang2024lmm,
  title={Lmm-pcqa: Assisting point cloud quality assessment with lmm},
  author={Zhang, Zicheng and Wu, Haoning and Zhou, Yingjie and Li, Chunyi and Sun, Wei and Chen, Chaofeng and Min, Xiongkuo and Liu, Xiaohong and Lin, Weisi and Zhai, Guangtao},
  booktitle={Proceedings of the 32nd ACM International Conference on Multimedia},
  pages={7783--7792},
  year={2024}
}

@inproceedings{gupta2025pit,
  title={PIT-QMM: A Large Multimodal Model for No-Reference Point Cloud Quality Assessment},
  author={Gupta, Shashank and Phillips, Gregoire and Bovik, Alan C},
  booktitle={2025 IEEE International Conference on Image Processing (ICIP)},
  pages={2085--2090},
  year={2025},
  organization={IEEE}
}

@inproceedings{poinqbench,
author = {Wang, Duanchu and Li, Cheng and Yang, Junjie and Huang, Jing and Cheng, Zihang and Gao, Zhi and Zhu, Bohong and Wang, Di},
title = {PointQ-Bench: Benchmarking Diagnostic and Interpretable Point Cloud Quality Assessment},
year = {2026},
isbn = {9798400722134},
publisher = {Association for Computing Machinery},
address = {New York, NY, USA},
url = {https://doi.org/10.1145/3767308.3836267},
doi = {10.1145/3767308.3836267},
booktitle = {Proceedings of the 34th ACM International Conference on Multimedia},
pages = {9929–9938},
numpages = {10},
location = {Rio de Janeiro, Brazil},
series = {MM '26}
}

@inproceedings{chakraborty2026dal,
  title={DAL-PCQA: Enabling Distortion-Level and Language-Driven Reasoning for Point Cloud Quality Assessment},
  author={Chakraborty, Swarna and Ara{\'u}jo, Gabriel De Castro and Faria, Syeda Tasmi and Carvalho, Marcelo M and Farias, Mylene CQ},
  booktitle={2026 18th International Conference on Quality of Multimedia Experience (QoMEX)},
  pages={1--7},
  year={2026},
  organization={IEEE}
}

@ARTICLE{sjtu-pcqa,
  author={Yang, Q. and Chen, H. and Ma, Z. and Xu, Y. and Tang, R. and Sun, J.},
  journal={IEEE Trans. on Multimedia}, 
  title={Predicting the Perceptual Quality of Point Cloud: A 3D-to-2D Projection-Based Exploration}, 
  year={2021},
  volume={23},
  number={},
  pages={3877-3891}}

@ARTICLE{wpc,
  author={Liu, Qi and Su, Honglei and Duanmu, Zhengfang and Liu, Wentao and Wang, Zhou},
  journal={IEEE Trans. on Visualization and Computer Graphics}, 
  title={Perceptual Quality Assessment of Colored 3D Point Clouds}, 
  year={2023},
  volume={29},
  number={8},
  pages={3642-3655}}

@article{liu2023point,
  title={Point cloud quality assessment: Dataset construction and learning-based no-reference metric},
  author={Liu, Yipeng and Yang, Qi and Xu, Yiling and Yang, Le},
  journal={ACM Trans. on Multimedia Computing, Communications and Applications},
  volume={19},
  number={2s},
  pages={1--26},
  year={2023},
  publisher={ACM New York, NY}
}

@article{ak2024basics,
  title={BASICS: Broad quality assessment of static point clouds in a compression scenario},
  author={Ak, Ali and Zerman, Emin and Quach, Maurice and Chetouani, Aladine and Smolic, Aljosa and Valenzise, Giuseppe and Le Callet, Patrick},
  journal={IEEE Transactions on Multimedia},
  volume={26},
  pages={6730--6742},
  year={2024},
  publisher={IEEE}
}

@misc{ITU-R500,
  howpublished = {ITU Rec. BT.500-15},
  title = {{Methodologies for the Subjective Assessment of the Quality of Television Images} },
  year = {2023}
}

@misc{ITU-P910,
  howpublished = {ITU-T Rec. P.910},
  title = {{Subjective Video Quality Assessment Methods for Multimedia Applications} },
  year = {2023}
}

@inproceedings{su2019perceptual,
  title={Perceptual quality assessment of 3D point clouds},
  author={Su, Honglei and Duanmu, Zhengfang and Liu, Wentao and Liu, Qi and Wang, Zhou},
  booktitle={2019 IEEE International Conference on Image Processing (ICIP)},
  pages={3182--3186},
  year={2019},
  organization={IEEE}
}

@inproceedings{perry2020quality,
  title={Quality evaluation of static point clouds encoded using MPEG codecs},
  author={Perry, Stuart and Cong, Huy Phi and da Silva Cruz, Lu{\'\i}s A and Prazeres, Jo{\~a}o and Pereira, Manuela and Pinheiro, Antonio and Dumic, Emil and Alexiou, Evangelos and Ebrahimi, Touradj},
  booktitle={2020 IEEE International Conference on Image Processing (ICIP)},
  pages={3428--3432},
  year={2020},
  organization={IEEE}
}

@inproceedings{alexiou2020towards,
  title={Towards a point cloud structural similarity metric},
  author={Alexiou, E. and Ebrahimi, T.},
  booktitle={2020 IEEE Intern. Conf. on Multimedia \& Expo Workshops (ICMEW)},
  pages={1--6},
  year={2020},
  organization={IEEE}
}

@inproceedings{diniz2020multi,
  title={Multi-distance point cloud quality assessment},
  author={Diniz, Rafael and Freitas, Pedro Garcia and Farias, Mylene CQ},
  booktitle={2020 IEEE International Conference on Image Processing (ICIP)},
  pages={3443--3447},
  year={2020},
  organization={IEEE}
}

@article{diniz2021color,
  title={Color and geometry texture descriptors for point-cloud quality assessment},
  author={Diniz, Rafael and Freitas, Pedro Garcia and Farias, Mylene CQ},
  journal={IEEE Signal Processing Letters},
  volume={28},
  pages={1150--1154},
  year={2021},
  publisher={IEEE}
}

@inproceedings{meynet2020pcqm,
  title={{PCQM}: A full-reference quality metric for colored 3D point clouds},
  author={Meynet, G. and Nehm{\'e}, Y. and Digne, J. and Lavou{\'e}, G.},
  booktitle={2020 12th Intern. Conf. on Quality of Multimedia Experience (QoMEX)},
  pages={1--6},
  year={2020},
  organization={IEEE}
}

@ARTICLE{Yang2020,
  author={Yang, Q. and Ma, Z. and Xu, Y. and Li, Z. and Sun, J.},
  journal={IEEE Trans. on Pattern Analysis and Machine Intelligence}, 
  title={Inferring Point Cloud Quality via Graph Similarity}, 
  year={2022},
  volume={44},
  number={6},
  pages={3015-3029}}

@inproceedings{chetouani2021deep,
  title={Deep learning-based quality assessment of 3d point clouds without reference},
  author={Chetouani, Aladine and Quach, Maurice and Valenzise, Giuseppe and Dufaux, Fr{\'e}d{\'e}ric},
  booktitle={2021 IEEE International Conference on Multimedia \& Expo Workshops (ICMEW)},
  pages={1--6},
  year={2021}}

@inproceedings{fan2022no,
  title={A no-reference quality assessment metric for point cloud based on captured video sequences},
  author={Fan, Y. and Zhang, Z. and Sun, W. and Min, X. and Liu, N. and Zhou, Q. and He, J. and Wang, Q. and Zhai, G.},
  booktitle={2022 IEEE 24th Intern. Workshop on Multimedia Signal Processing (MMSP)},
  pages={1--5},
  year={2022},
  organization={IEEE},
}

@INPROCEEDINGS{Tilba23,
  author={Tliba, M. and Chetouani, A. and Valenzise, G. and Dufaux, F.},
  booktitle={2023 IEEE Intern. Conf. on Acoustics, Speech and Signal Processing (ICASSP)}, 
  title={PCQA-Graphpoint: Efficient Deep-Based Graph Metric for Point Cloud Quality Assessment}, 
  year={2023},
  volume={},
  number={},
  pages={1-5}}

@article{chen2024no,
  title={No-reference point cloud quality assessment via graph convolutional network},
  author={Chen, Wu and Jiang, Qiuping and Zhou, Wei and Shao, Feng and Zhai, Guangtao and Lin, Weisi},
  journal={IEEE Transactions on Multimedia},
  year={2024},
  publisher={IEEE}
}

@article{liu2021pqa,
  title={PQA-Net: Deep no reference point cloud quality assessment via multi-view projection},
  author={Liu, Q. and Yuan, H. and Su, H. and Liu, H. and Wang, Y. and Yang, H. and Hou, J.},
  journal={IEEE Trans. on circuits and systems for video technology},
  volume={31},
  number={12},
  pages={4645--4660},
  year={2021},
  publisher={IEEE}
}

@article{zhang2024gms,
  title={{GMS-3DQA}: Projection-based grid mini-patch sampling for 3d model quality assessment},
  author={Zhang, Z. and Sun, W. and Wu, H. et al.},
  journal={ACM Trans. on Multimedia Computing, Communications and Applications},
  volume={20},
  number={6},
  pages={1--19},
  year={2024},
  publisher={ACM New York, NY}
}

@inproceedings{chakraborty2025mt,
  title={MT-DPCQA: A Multimodal Time-aware Learning Approach for No-Reference Dynamic Point Cloud Quality Assessment},
  author={Chakraborty, Swarna and Farias, Mylene CQ},
  booktitle={Proceedings of the 33rd ACM International Conference on Multimedia},
  pages={7113--7122},
  year={2025}
}

@inproceedings{ijcaimm-pcqa,
  title     = {{MM-PCQA}: Multi-Modal Learning for No-reference Point Cloud Quality Assessment},
  author    = {Zhang, Z. and Sun, W. and Min, X. and Wang, Q. and He, J. and Zhou, Q. and Zhai, G.},
  booktitle = {Proc. of the 32 Intern. Joint Conf. on
               Artificial Intelligence},
  publisher = {International Joint Conferences on Artificial Intelligence Organization},
  pages     = {1759--1767},
  year      = {2023},
  month     = {8}
}

@inproceedings{mithila2026convolutions,
  title={Convolutions Need Registers Too: HVS-Inspired Dynamic Attention for Video Quality Assessment},
  author={Mithila, Mayesha Maliha Rahman and Farias, Mylene CQ},
  booktitle={Proceedings of the ACM Multimedia Systems Conference 2026},
  pages={37--48},
  year={2026}
}

@inproceedings{prado2025vigblif,
  title={ViGBLiF: A Graph-Based Approach to No-Reference Light Field Image Quality Assessment},
  author={Prado, Myllena A and Farias, Myl{\`e}ne CQ},
  booktitle={2025 17th International Conference on Quality of Multimedia Experience (QoMEX)},
  pages={1--7},
  year={2025},
  organization={IEEE}
}

@inproceedings{qbench,
  title={Q-Bench: A Benchmark for General-Purpose Foundation Models on Low-level Vision},
  author={Wu, Haoning and Zhang, Zicheng and Zhang, Erli and Chen, Chaofeng and Liao, Liang and Wang, Annan and Li, Chunyi and Sun, Wenxiu and Yan, Qiong and Zhai, Guangtao and others},
  booktitle={The Twelfth International Conference on Learning Representations},
  year={2024}
}

@inproceedings{wu2024qinstruct,
  title={Q-instruct: Improving low-level visual abilities for multi-modality foundation models},
  author={Wu, Haoning and Zhang, Zicheng and Zhang, Erli and Chen, Chaofeng and Liao, Liang and Wang, Annan and Xu, Kaixin and Li, Chunyi and Hou, Jingwen and Zhai, Guangtao and others},
  booktitle={Proceedings of the IEEE/CVF conference on computer vision and pattern recognition},
  pages={25490--25500},
  year={2024}
}

@inproceedings{watanabe2025full,
  title={Full-Reference Point Cloud Quality Assessment with Multimodal Large Language Models},
  author={Watanabe, Ryosuke and Konno, Tomoaki and Sankoh, Hiroshi and Tanaka, Bryan and Kobayashi, Tatsuya},
  booktitle={ICASSP 2025-2025 IEEE International Conference on Acoustics, Speech and Signal Processing (ICASSP)},
  pages={1--5},
  year={2025},
  organization={IEEE}
}

@ARTICLE{xie24,
  author={Xie, W. and Liu, Y. and Wang, K. and Wang, M.},
  journal={IEEE Signal Processing Letters}, 
  title={LLM-Guided Cross-Modal Point Cloud Quality Assessment: A Graph Learning Approach}, 
  year={2024},
  volume={31},
  pages={2250-2254},
  }

@inproceedings{liu2025clip,
  title={CLIP-PCQA: Exploring subjective-aligned vision-language modeling for point cloud quality assessment},
  author={Liu, Yating and Zhang, Yujie and Shan, Ziyu and Xu, Yiling},
  booktitle={Proceedings of the AAAI Conference on Artificial Intelligence},
  volume={39},
  number={6},
  pages={5694--5702},
  year={2025}
}

@article{zhu20243dta,
  title={3DTA: No-reference 3D point cloud quality assessment with twin attention},
  author={Zhu, Linxia and Cheng, Jun and Wang, Xu and Su, Honglei and Yang, Huan and Yuan, Hui and Korhonen, Jari},
  journal={IEEE Transactions on Multimedia},
  volume={26},
  pages={10489--10502},
  year={2024},
  publisher={IEEE}
}

@inproceedings{hamidi2025mvaw,
  title={MVAW-PCQA: A No-reference Point Cloud Quality Assessment via Multi-View Adaptive Weighting},
  author={Hamidi, MohammadAli and Porcu, Simone and Floris, Alessandro and Atzori, Luigi},
  booktitle={2025 17th International Conference on Quality of Multimedia Experience (QoMEX)},
  pages={1--7},
  year={2025},
  organization={IEEE}
}

@inproceedings{shan2024contrastive,
  title={Contrastive pre-training with multi-view fusion for no-reference point cloud quality assessment},
  author={Shan, Ziyu and Zhang, Yujie and Yang, Qi and Yang, Haichen and Xu, Yiling and Hwang, Jenq-Neng and Xu, Xiaozhong and Liu, Shan},
  booktitle={2024 IEEE/CVF Conference on Computer Vision and Pattern Recognition (CVPR)},
  pages={25942--25951},
  year={2024},
  organization={IEEE}
}

@inproceedings{seo2026r3,
  title={R3-PCQA: Ray-Reprojection-Reinforcement for No-Reference 3D Point Cloud Quality Assessment},
  author={Seo, Junhyuk and Seo, Sanghyuk and Kim, Dawoon and Oh, Heeseok},
  booktitle={Proceedings of the IEEE/CVF Conference on Computer Vision and Pattern Recognition},
  pages={9996--10005},
  year={2026}
}

@inproceedings{li2026dsp,
  title={DSP-PCQA: Integrating Multiple Perception Preferences for Point Cloud Quality Assessment},
  author={Li, Mingxuan and Zhang, Fazhan and Hou, Zhenzhe and Huang, Zihao and Fu, Bohan and Hu, Runze and Chu, Xiaohui},
  booktitle={Proceedings of the AAAI Conference on Artificial Intelligence},
  volume={40},
  number={8},
  pages={6333--6341},
  year={2026}
}

@inproceedings{xiong2026point,
  title={Point cloud quality assessment via multi-view structure-aware feature fusion},
  author={Xiong, Jian and Jiang, Lingxia and Long, Xianzhong and Wang, Miaohui and Gao, Hao},
  booktitle={Proceedings of the AAAI Conference on Artificial Intelligence},
  volume={40},
  number={21},
  pages={17886--17894},
  year={2026}
}

@article{zhang2026qd,
  title={QD-PCQA: Quality-Aware Domain Adaptation for Point Cloud Quality Assessment},
  author={Zhang, Guohua and Jin, Jian and Liu, Meiqin and Yao, Chao and Lin, Weisi},
  journal={arXiv preprint arXiv:2603.03726},
  year={2026}
}

@inproceedings{li2026points,
  title={Points Meet Pixels: Bridging 2D Vision-Language Model and 3D Perception Gaps for Point Cloud Quality Assessment},
  author={Li, Mingxuan and Huang, Zihao and Chu, Xiaohui and Zhang, Fazhan and Fu, Bohan and Hu, Runze},
  booktitle={Proceedings of the AAAI Conference on Artificial Intelligence},
  volume={40},
  number={8},
  pages={6342--6350},
  year={2026}
}

@article{ye2026pcqa,
  title={PCQA-R1: Advancing generalized 3D point cloud quality assessment with reinforcement learning},
  author={Ye, Kangning and Li, Yunhao and Wu, Sijing and Zhu, Yucheng and Zhai, Guangtao},
  journal={arXiv preprint arXiv:2608.18627},
  year={2026}
}

@article{krippendorff1989content,
  title={Content analysis},
  author={Krippendorff, Klaus},
  journal={International encyclopedia of communication},
  number={226},
  pages={403--407},
  year={1989}
}

@article{hayes2007answering,
  title={Answering the call for a standard reliability measure for coding data},
  author={Hayes, Andrew F and Krippendorff, Klaus},
  journal={Communication methods and measures},
  volume={1},
  number={1},
  pages={77--89},
  year={2007},
  publisher={Taylor \& Francis}
}

@article{cohen1968weighted,
  title={Weighted kappa: Nominal scale agreement provision for scaled disagreement or partial credit.},
  author={Cohen, Jacob},
  journal={Psychological bulletin},
  volume={70},
  number={4},
  pages={213},
  year={1968},
  publisher={American Psychological Association}
}

@article{light1971measures,
  title={Measures of response agreement for qualitative data: some generalizations and alternatives.},
  author={Light, Richard J},
  journal={Psychological bulletin},
  volume={76},
  number={5},
  pages={365},
  year={1971},
  publisher={American Psychological Association}
}

@article{shrout1979intraclass,
  title={Intraclass correlations: uses in assessing rater reliability.},
  author={Shrout, Patrick E and Fleiss, Joseph L},
  journal={Psychological bulletin},
  volume={86},
  number={2},
  pages={420},
  year={1979},
  publisher={American Psychological Association}
}

@article{mcgraw1996forming,
  title={Forming inferences about some intraclass correlation coefficients.},
  author={McGraw, Kenneth O and Wong, Seok P},
  journal={Psychological methods},
  volume={1},
  number={1},
  pages={30},
  year={1996},
  publisher={American Psychological Association}
}

@inproceedings{liu2024improved,
  title={Improved baselines with visual instruction tuning},
  author={Liu, Haotian and Li, Chunyuan and Li, Yuheng and Lee, Yong Jae},
  booktitle={2024 IEEE/CVF Conference on Computer Vision and Pattern Recognition (CVPR)},
  pages={26286--26296},
  year={2024},
  organization={IEEE}
}

@article{zhu2025internvl3,
  title={Internvl3: Exploring advanced training and test-time recipes for open-source multimodal models},
  author={Zhu, Jinguo and Wang, Weiyun and Chen, Zhe and Liu, Zhaoyang and Ye, Shenglong and Gu, Lixin and Tian, Hao and Duan, Yuchen and Su, Weijie and Shao, Jie and others},
  journal={arXiv preprint arXiv:2504.10479},
  year={2025}
}

@article{bai2025qwen3,
  title={Qwen3-vl technical report},
  author={Bai, Shuai and Cai, Yuxuan and Chen, Ruizhe and Chen, Keqin and Chen, Xionghui and Cheng, Zesen and Deng, Lianghao and Ding, Wei and Gao, Chang and Ge, Chunjiang and others},
  journal={arXiv preprint arXiv:2511.21631},
  year={2025}
}

@inproceedings{xu2024pointllm,
  title={Pointllm: Empowering large language models to understand point clouds},
  author={Xu, Runsen and Wang, Xiaolong and Wang, Tai and Chen, Yilun and Pang, Jiangmiao and Lin, Dahua},
  booktitle={European Conference on Computer Vision},
  pages={131--147},
  year={2024},
  organization={Springer}
}

@inproceedings{qi2024shapellm,
  title={Shapellm: Universal 3d object understanding for embodied interaction},
  author={Qi, Zekun and Dong, Runpei and Zhang, Shaochen and Geng, Haoran and Han, Chunrui and Ge, Zheng and Yi, Li and Ma, Kaisheng},
  booktitle={European Conference on Computer Vision},
  pages={214--238},
  year={2024},
  organization={Springer}
}

@article{hu2022lora,
  title={Lora: Low-rank adaptation of large language models.},
  author={Hu, Edward J and Shen, Yelong and Wallis, Phillip and Allen-Zhu, Zeyuan and Li, Yuanzhi and Wang, Shean and Wang, Liang and Chen, Weizhu and others},
  journal={Iclr},
  volume={1},
  number={2},
  pages={3},
  year={2022}
}

@article{qiu2026mdm,
  title={MDM-PCQA: No-reference point cloud quality assessment method via multi-distortion modeling},
  author={Qiu, Teng and He, Zhouyan and Song, Yang and Jin, Chongchong and Luo, Ting},
  journal={Displays},
  pages={103443},
  year={2026},
  publisher={Elsevier}
}

@article{tious2024new,
  title={New challenges in point cloud visual quality assessment: a systematic review},
  author={Tious, Amar and Vigier, Toinon and Ricordel, Vincent},
  journal={Frontiers in Signal Processing},
  volume={4},
  pages={1420060},
  year={2024},
  publisher={Frontiers Media SA}
}

\end{document}